\documentclass[10pt,twocolumn,letterpaper]{article}

\usepackage[pagenumbers]{cvpr} % To force page numbers, e.g. for an arXiv version

\usepackage{microtype}

\definecolor{cvprblue}{rgb}{0.21,0.49,0.74}
\usepackage[pagebackref,breaklinks,colorlinks,allcolors=cvprblue]{hyperref}

\def\confName{CVPR}
\def\confYear{2027}

\usepackage{xcolor}
\usepackage{colortbl}
\usepackage[normalem]{ulem}
\usepackage{graphicx}
\usepackage{booktabs}
\usepackage{multirow}
\usepackage{adjustbox}
\usepackage{diagbox}
\usepackage{makecell}
\usepackage{pifont}
\newcommand{\cmark}{\ding{51}}
\newcommand{\xmark}{\ding{55}}
\usepackage{wrapfig}
\usepackage{graphicx}
\usepackage{booktabs}
\usepackage{bbding}

\title{Beyond Pseudo-Labeling: Retrieval-Augmented Visual Tuning for Semi-Supervised Learning in the Wild}

\author{Jing Wang, Lechao Cheng\Envelope, Shengeng Tang, Yaxiong Wang, Nan Pu, Zhun Zhong\Envelope\\
Hefei University of Technology, Hefei, China
}

\begin{document}
\maketitle
\footnotetext{Corresponding Author: chenglc@hfut.edu.cn, zhunzhong007@gmail.com}

\begin{abstract}
Semi-supervised learning (SSL) commonly exploits unlabeled data via confidence-thresholded pseudo-labeling, assuming that high confidence implies correctness. This assumption often fails in \emph{in-the-wild} regimes with strong distribution mismatch, where thresholding induces \emph{two-sided} selection bias (admitting high-confidence errors while discarding informative low-confidence samples) and shift further aggravates confidence \emph{miscalibration}. Their coupling makes single-threshold heuristics brittle, leading to confirmation bias and even the ``unlabeled hurts'' phenomenon. 
We propose \textbf{Retrieval-Augmented Visual Tuning (RAVT)}, which replaces pointwise pseudo-label acceptance with \emph{evidence-backed neighborhoods} conditioned on labeled queries. RAVT constructs reliable neighborhoods through hybrid retrieval that combines global semantic recall with patch-level ranking, and strengthens semantic consistency using implicit textual cues. Learning is driven by non-local neighborhood evidence and followed by supervised anchored tuning to stabilize representations. 
Across four progressively harder mismatch settings, RAVT is particularly effective in in-the-wild regimes, including cross-dataset and multi-source heterogeneous unlabeled pools, where it consistently mitigates negative transfer and delivers more stable cross-distribution generalization, achieving substantial gains over strong pseudo-labeling baselines. In standard near-i.i.d. SSL settings, RAVT can also serve as a plug-in component for existing pseudo-labeling methods and further improve their performance.

% Semi-Supervised Learning (SSL) fundamentally relies on pseudo-labeling, predicated on the assumption that high-confidence predictions indicate correctness. However, this assumption collapses in real-world scenarios marked by distribution shifts, class imbalance, or open-set noise, often rendering models "confidently wrong". In this paper, we formally decompose pseudo-labeling error into two distinct sources—\emph{intrinsic selection bias} and \emph{miscalibration}—demonstrating why standard pseudo-labeling strategies remain insufficient. To address these limitations, we propose \textbf{Retrieval-Augmented Visual Tuning (RAVT)}, a framework that repurposes unlabeled data not as mere targets, but as a non-parametric memory bank for support evidence. RAVT employs a Hybrid Retrieval strategy combining global vector retrieval with a novel Visual BM25—which adapts classical IDF weighting to ``visual words''—to capture both high-level semantics and fine-grained local patterns. By aggregating features from retrieved neighbors, our approach constructs a non-parametric ensemble that effectively corrects miscalibration. Extensive experiments demonstrate our method's robustness: in challenging \textbf{multi-source heterogeneous settings} on CIFAR-10, RAVT surpasses state-of-the-art methods by over \textbf{13\%}, successfully preventing the performance collapse observed in existing baselines.

\end{abstract}

\section{Introduction}

Deep learning has achieved strong performance in computer vision, but this progress is largely enabled by massive labeled datasets whose collection is expensive and slow~\cite{deng2009imagenet}. Semi-supervised learning (SSL) alleviates this bottleneck by leveraging a small labeled set together with abundant unlabeled data. A dominant line of SSL methods, such as FixMatch~\cite{sohn2020fixmatch} and its variants~\cite{zhang2021flexmatch,wang2022freematch}, relies on \emph{pseudo-labeling}: the model predicts labels for unlabeled samples, retains predictions above a confidence threshold, and uses them as additional supervision. While effective on curated i.i.d.-like benchmarks, this paradigm often breaks down in real-world \emph{in-the-wild} settings, where unlabeled data can exhibit extreme distribution shift.

We attribute this reliability gap to a core weakness of confidence-based pseudo-labeling selection under distribution shift. First, confidence thresholding induces \textbf{intrinsic selection bias}: it can both admit high-confidence yet incorrect samples, such as open-set or boundary cases, and discard low-confidence but correct samples, such as long-tailed~\cite{fang2023separating} or shifted-but-correct instances.

Second, mismatch aggravates \textbf{miscalibration}, where the model assigns spuriously high probabilities to incorrect predictions, so confidence ceases to reliably reflect correctness~\cite{guo2017calibration}. Importantly, these two failure modes are coupled in thresholding: tuning the threshold both changes which unlabeled samples contribute to training and presumes that confidence faithfully tracks correctness. As a result, confidence-based heuristics cannot jointly mitigate two-sided selection bias and miscalibration under shift, so self-training tends to reinforce confidently wrong pseudo-labels while ignoring informative hard or rare samples, amplifying confirmation bias~\cite{arazo2019unsupervised} and harming cross-distribution generalization.

This motivates a more controllable alternative to global threshold filtering, especially for in-the-wild unlabeled distribution mismatch: \textit{constructing neighborhood-level evidence conditioned on labeled queries.} Instead of treating unlabeled data as pointwise pseudo-label targets, we view the unlabeled pool as a source of supportive evidence. Concretely, we use each labeled sample as a query to retrieve semantically related neighbors from the unlabeled set, and then form learning signals through non-local evidence aggregation and neighborhood consistency modeling. This shifts supervision from isolated high-confidence predictions to \emph{neighborhood evidence}.

Based on these insights, we propose \textbf{Retrieval-Augmented Visual Tuning (RAVT)}, which exploits unlabeled data through evidence-backed neighborhoods rather than pointwise pseudo-label acceptance. In Stage I, RAVT retrieves a semantically coherent neighborhood for each labeled query using hybrid retrieval~\cite{yates2021pretrained}, including global semantic recall and patch-level ranking, and enforces semantic consistency with implicit textual cues, producing a retrieval-augmented representation for adapter updates. This design reduces appearance-driven false neighbors and makes the training signal depend on neighborhood support instead of a single model confidence score. In Stage II, we perform supervised anchored tuning on labeled data to stabilize representations and suppress neighborhood-induced drift.

We evaluate RAVT under four progressively more challenging settings, spanning standard SSL to strong distribution shift and multi-source heterogeneous scenarios. The results reveal a clear contrast: when unlabeled data deviates substantially from the labeled distribution, either under single-source shift or multi-source mixtures, confidence-based pseudo-labeling approaches often fail to provide consistent gains and can even exhibit \emph{``unlabeled hurts''}. In contrast, by constructing neighborhood-level evidence with semantic alignment constraints, RAVT substantially mitigates degradation under shift and delivers more stable and consistent cross-distribution generalization. In standard near-i.i.d. SSL settings, RAVT can also be used as a plug-in component for existing pseudo-labeling methods, improving their performance while preserving their original training recipes.

We summarize our contributions as follows:
\vspace{-0.05in}
\begin{itemize}
    \item We analyze why confidence-based pseudo-labeling degrades under distribution shift via two coupled factors: intrinsic selection bias and miscalibration, whose interaction amplifies confirmation bias.

    \item We propose RAVT, a retrieval-augmented SSL framework that replaces pointwise confidence filtering with neighborhood evidence conditioned on labeled queries, enabled by hybrid retrieval and semantic alignment for robust unlabeled utilization.

    \item We devise a four-level evaluation suite with increasing mismatch difficulty, showing that RAVT is effective under \emph{in-the-wild} shift and can be seamlessly combined with pseudo-labeling to further improve performance.
\end{itemize}
\vspace{-0.05in}

\section{Related Works}

\noindent \textbf{Semi-Supervised Learning (SSL)} is largely built on \emph{pseudo-labeling}~\cite{lee2013pseudo} and \emph{consistency regularization}~\cite{laine2016temporal}. A dominant paradigm uses confidence-based pseudo-labels to supervise strongly augmented unlabeled samples, as exemplified by FixMatch~\cite{sohn2020fixmatch}. Subsequent methods mainly improve sample selection or weighting, including FlexMatch~\cite{zhang2021flexmatch}, FreeMatch~\cite{wang2022freematch}, and SoftMatch~\cite{chen2023softmatch}, while recent methods~\cite{MOHAMMADI2026123735,zhang2025towards} improves sample reliability through attention-based consistency. However, these methods still largely rely on confidence as a proxy for pseudo-label correctness, which becomes unreliable under distribution mismatch. In contrast, we treat unlabeled samples as \emph{support evidence} for labeled queries, retrieving semantically related neighborhoods and constructing supervision from aggregated neighborhood evidence rather than global confidence filtering, enabling more robust use of shifted or heterogeneous unlabeled data.

\noindent\textbf{Retrieval-Augmented Learning.} Information retrieval (IR) provides a principled way to select relevant evidence from large corpora. BM25~\cite{robertson1995okapi}, a representative classical ranker, remains a strong retrieval baseline for estimating query--document relevance. Building on this idea, retrieval-augmented learning has become prevalent in NLP and multimodal systems, where models query external memories or knowledge bases for complementary context~\cite{long2022retrieval,chen2022murag,marino2021krisp,yasunaga2022retrieval}. Our work follows this paradigm but targets \emph{semi-supervised learning}. We treat the unlabeled pool as queryable evidence and construct neighborhood supervision via hybrid retrieval, using dense semantic retrieval, with BM25-style scoring for fine-grained cues, thereby improving SSL robustness under distribution mismatch.

\section{Methods}
\begin{figure}[t]
\centerline{\includegraphics[width=\linewidth]{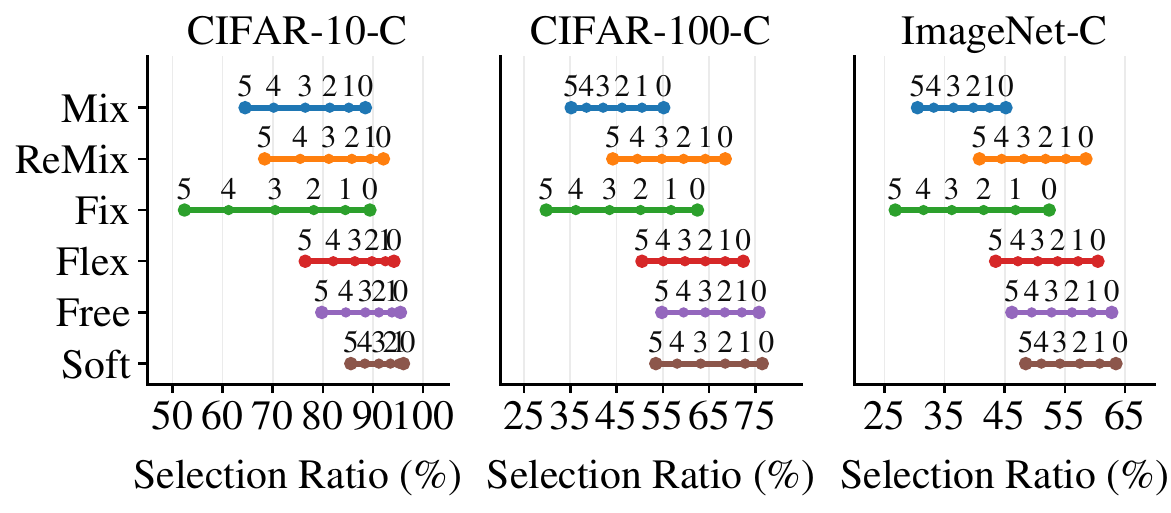}}
%\vspace{-2mm}
\caption{\textbf{Pseudo-Label Selection Ratio under Distribution Shifts.} This reports the percentage of unlabeled samples selected (i.e., confidence exceeding the threshold) by different SSL methods on CIFAR-10-C, CIFAR-100-C, and ImageNet-C across varying corruption severities (0–5).}
\vspace{-3mm}
\label{fig:Selection Ratio}
\end{figure}
\begin{figure}[t]
\centerline{\includegraphics[width=\linewidth]{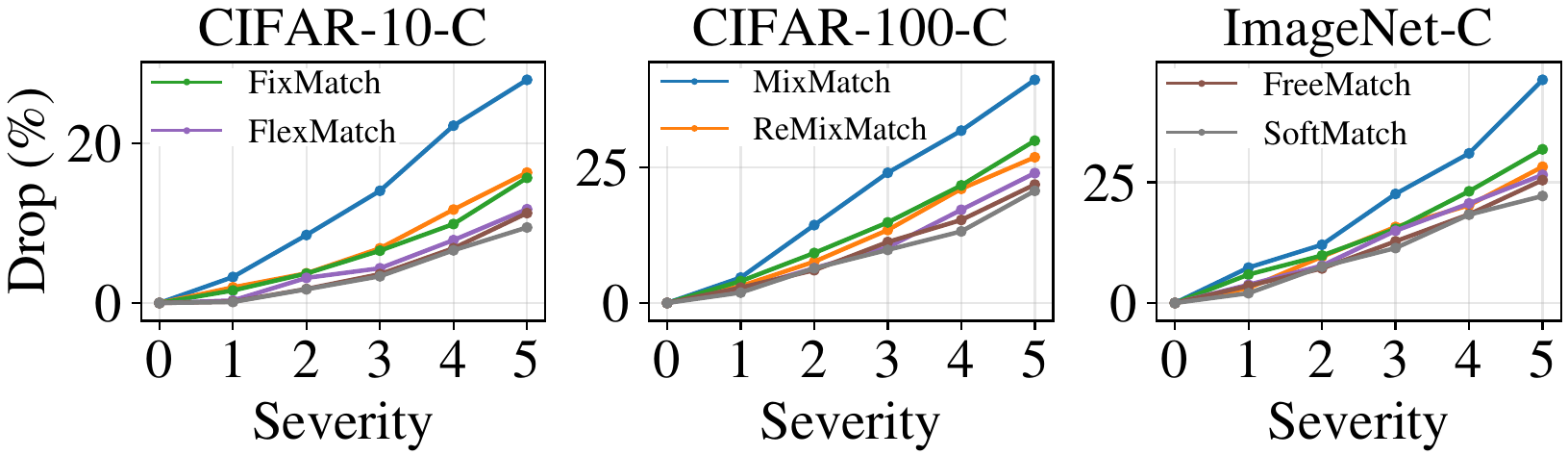}}
%\vspace{-2mm}
\caption{\textbf{Performance Degradation of SSL Methods under Distribution Shift.} This figure reports the accuracy drop (\%) of various semi-supervised baselines on CIFAR-10-C, CIFAR-100-C, and ImageNet-C as the corruption severity increases from 0 to 5.}
\vspace{-3mm}
\label{fig:Performance Degradation}
\end{figure}
\begin{figure}[t]
\centerline{\includegraphics[width=\linewidth]{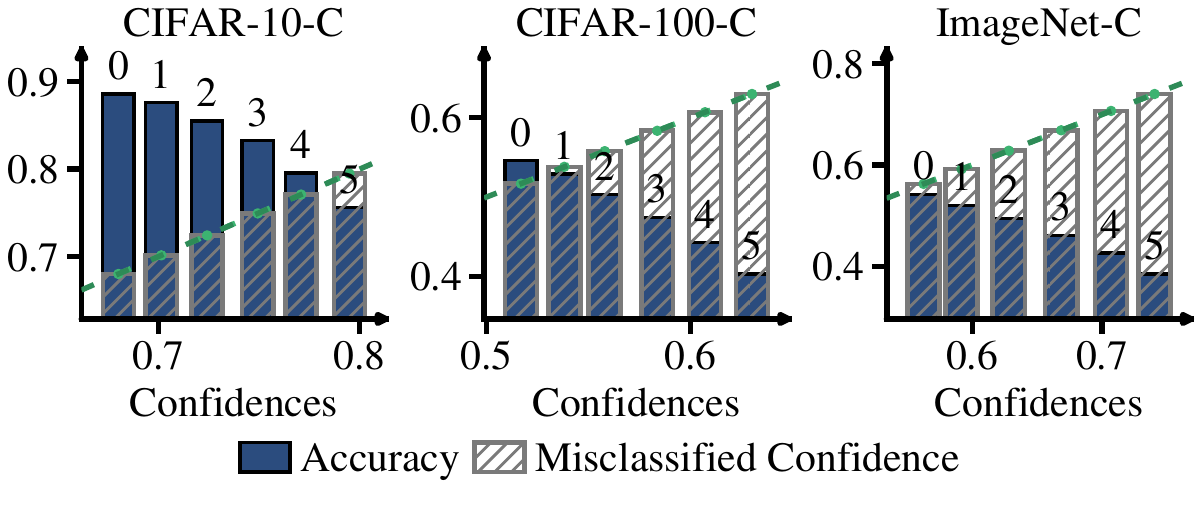}}
%\vspace{-2mm}
\caption{\textbf{Calibration Failure under Distribution Shift.} This figure compares the model's Accuracy (solid bars) against the Confidence on Misclassified Samples (hatched bars) across increasing corruption severities (0–5). While accuracy drops significantly, the confidence on erroneous predictions remains high, indicating the model is "confidently wrong."}
\label{fig:Confidences}
%\vspace{-6mm}
\end{figure}
\subsection{Why Pseudo-Labeling Fails in the Wild}
Despite strong results on curated, near-distribution benchmarks (e.g., CIFAR-10~\cite{krizhevsky2009learning}, SVHN~\cite{netzer2011reading}) where cluster/low-density assumptions plausibly hold and confidence is relatively well calibrated, pseudo-labeling (PL) is brittle \emph{in the wild}. Real deployments routinely face covariate and appearance shift, class-prior shift~\cite{sugiyama2012machine}, long tails~\cite{kang2019decoupling}, and open-set~\cite{bendale2016towards} contamination, all of which degrade calibration and violate sample-selection assumptions. Consequently, thresholding by confidence no longer “purifies” the unlabeled pool, and self-training can amplify systematic errors. We therefore make explicit the two proximate causes that govern PL’s success or failure.

Let $C(u)=\max_y \tilde{\mathbf y}(u)_y$ be the weak-view confidence for $u\in\mathcal D_u$, and define the selected pool
$\mathcal U_\tau=\{u\in\mathcal D_u:\,C(u)\ge\tau\}$ with mass $p_\tau=\Pr(C\ge\tau)$.
Write $\hat{y}(u)=\arg\max_y \tilde{\mathbf y}(u)_y$ and let $y^\ast(u)$ denote the (unknown) true label.
The pseudo-label error rate on the confidence-selected pool is
{\small
\[
\varepsilon_{\text{pl}\mid\tau}
=\Pr\!\big[\hat{y}(u)\neq y^\ast(u)\,\big|\,u\in\mathcal U_\tau\big].
\]
}
Define the reliability curve $A(c)=\Pr(\text{correct}\mid C=c)$ and the calibration gap $\delta_{\text{cal}}(c)=c-A(c)$ \citep{guo2017calibration}.
A simple conditioning argument then yields the decomposition
{\small
\[
\varepsilon_{\text{pl}\mid\tau}
=1-\mathbb{E}[C\mid C\!\ge\!\tau]\;+\;\mathbb{E}[\delta_{\text{cal}}(C)\mid C\!\ge\!\tau]
\]
}
which separates an \emph{intrinsic selection} term $1-\mathbb{E}[C\mid C\!\ge\!\tau]$
(from biased inclusion of boundary/rare/open-set samples even at high $C$)
from a \emph{miscalibration} term $\mathbb{E}[\delta_{\text{cal}}(C)\mid C\!\ge\!\tau]$
(when confidence overstates correctness under shift).

% This decomposition propagates to a proxy target-risk bound:
% \[
% \resizebox{\linewidth}{!}{$
% R_T(f_\theta) \lesssim R_{\text{sup}}(f_\theta) + \lambda_u r(t) p_\tau
% \Big(1-\mathbb{E}[C\mid C\!\ge\!\tau]+\mathbb{E}[\delta_{\text{cal}}(C)\mid C\!\ge\!\tau]\Big)
% $}
% \]
% \[
% R_T(f_\theta)\ \lesssim\ R_{\text{sup}}(f_\theta)\;+\;\lambda_u\,r(t)\,p_\tau\,
% \Big(1-\mathbb{E}[C\mid C\!\ge\!\tau]+\mathbb{E}[\delta_{\text{cal}}(C)\mid C\!\ge\!\tau]\Big)
% \]
% highlighting two levers that must be \emph{simultaneously} controlled for PL to help in practice:
% (i) reduce the selected-pool error by mitigating selection bias (class-imbalance, boundary scarcity, open-set filtering, etc.);
% and (ii) restore calibration on the weak-view predictions used for gating (temperature/energy scaling, EMA teachers, or ensembling ).
%Absent both, raising $\tau$ merely concentrates high-confidence mistakes and increases $R_T$—explaining why PL often fails outside controlled, near-distribution settings.

\paragraph{Remark.}
We validate these failure modes under a controlled clean-labeled / corrupted-unlabeled shift on CIFAR and ImageNet (Figs.~\ref{fig:Selection Ratio}--\ref{fig:Performance Degradation}), where unlabeled images are synthesized using standard corruption operators with increasing severity~\cite{hendrycks2019benchmarking}. 
Fig.~\ref{fig:Confidences} shows a clear calibration breakdown under shift: as severity increases, accuracy drops while the model remains overconfident on misclassified samples, indicating a pronounced decoupling between confidence and correctness in the high-confidence region. 
This overconfidence directly undermines confidence based selection (Fig.~\ref{fig:Selection Ratio}): although the retention rate decreases as the shift strengthens, the selected subset is not reliably cleaner---the conditional error among retained pseudo-labels remains high because confidence no longer predicts correctness. 
Moreover, the shift alters the difficulty structure of the unlabeled pool (more hard/ambiguous instances), so thresholding can simultaneously admit high-confidence errors (FP-type) and discard correct-but-underconfident samples (FN-type), reducing both label quality and coverage. 
As a consequence, self-training continues to ingest a non-trivial amount of erroneous supervision, reinforcing confirmation bias and leading to the pronounced performance degradation of confidence-threshold pseudo-labeling under distribution shift (Fig.~\ref{fig:Performance Degradation}).

\begin{figure*}[t!]
\vspace{-5mm}
\centerline{\includegraphics[width=0.95\textwidth]{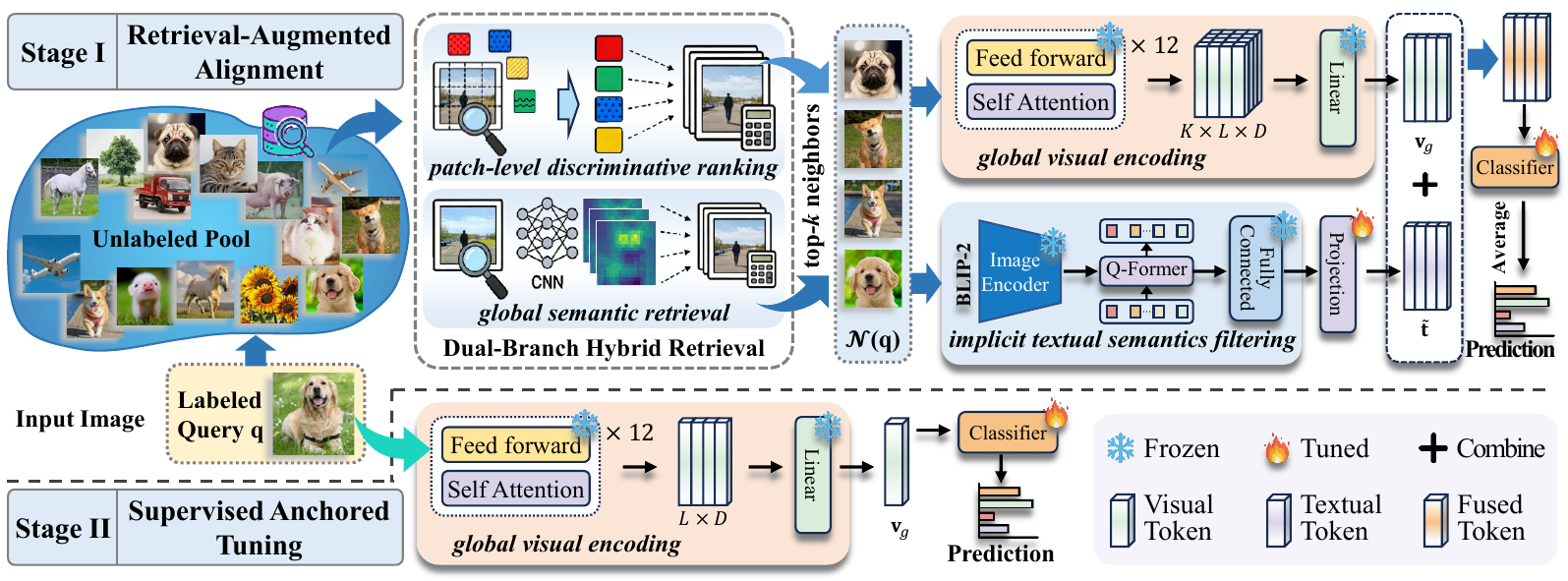}}
\caption{\textbf{RAVT framework overview}. Given a labeled query, \textbf{Stage I} (Retrieval-Augmented Alignment) constructs a semantically coherent unlabeled neighborhood via dual-branch hybrid retrieval (global semantic retrieval + patch-level discriminative ranking), injects implicit textual semantics for semantic filtering/alignment, and aggregates non-local visual–language evidence to update lightweight adapters. \textbf{Stage II} (Supervised Anchored Tuning) then fine-tunes the adapters on labeled data to re-anchor predictions to ground truth and stabilize training.}
\vspace{-5mm}
\label{fig:framework}
\end{figure*}
\subsection{Retrieval-Augmented Visual Tuning}
These observations suggest that pseudo-labeling under distribution shift is brittle not merely due to threshold selection, but to its inherently \emph{pointwise} mechanism: unlabeled samples are accepted or rejected by confidence scores that can be severely miscalibrated under shift. RAVT therefore replaces global confidence filtering with \emph{neighborhood-level evidence construction conditioned on labeled queries} (cf. Fig.~\ref{fig:framework}). Stage~I retrieves coherent unlabeled neighborhoods around clean labeled anchors and aggregates their evidence, reducing reliance on individual confidence scores and mitigating false-positive/false-negative errors. Hybrid retrieval and implicit textual semantics improve neighborhood quality, while Stage~II re-anchors training on clean labeled data to suppress drift.

\paragraph{Problem Formulation and Foundations.}
We consider a semi-supervised classification setting with a labeled set
$\mathcal{D}_\ell=\{(x_i,y_i)\}_{i=1}^{n_\ell}$, where $y_i\in\{1,\dots,C\}$,
and an unlabeled set $\mathcal{D}_u=\{u_j\}_{j=1}^{n_u}$.
We denote by $a_w(\cdot)$ and $a_s(\cdot)$ the weak and strong views, respectively.
For visual representation, we adopt a frozen image encoder $\phi_v(\cdot)$ (e.g., ViT~\cite{dosovitskiy2020image} or ALBEF~\cite{li2021align}).
Given an input image $x$, the encoder outputs local visual tokens
$\mathbf{V}_{\mathrm{loc}}(x)\in\mathbb{R}^{L\times D}$ and a global visual embedding
$\mathbf{v}_{g}(x)\in\mathbb{R}^{D}$.
For implicit textual semantics, we use a frozen BLIP-2~\cite{li2023blip} model $\phi_t(\cdot)$ to produce a text feature
$\mathbf{t}(x)\in\mathbb{R}^{D_t}$, which is projected into the visual embedding space via a learnable linear adapter
$\mathbf{\tilde t}(x)=\mathbf{W}\mathbf{t}(x)\in\mathbb{R}^{D}$ with $\mathbf{W}\in\mathbb{R}^{D\times D_t}$.
To enable efficient global retrieval over unlabeled data, we precompute and $\ell_2$-normalize
$\{\mathbf{v}_{g}(u)\mid u\in\mathcal{D}_u\}$, and build an approximate $k$-NN index $\mathcal{I}$
using FAISS-HNSW~\cite{johnson2019billion,malkov2018efficient} with cosine similarity.

\paragraph{Stage I: Retrieval-Augmented Alignment.} 
Given a labeled query $\mathbf{q}\in\mathcal{D}_\ell$, we first retrieve a top-$k$ neighborhood
$\mathcal{N}(\mathbf{q})\subset\mathcal{D}_u$ from the unlabeled pool (details of retrieval are deferred to the following section). For each neighbor $r\in\mathcal{N}(\mathbf{q})$, we extract a global visual embedding
$\mathbf{v}_{g}(r)\in\mathbb{R}^{D}$ using the frozen visual encoder and map it into the original label-discriminative space.
Rather than relying on a single unlabeled instance and its potentially overconfident prediction, we aggregate predictions across the non-local neighborhood, forming a \emph{cluster-level prediction} for the labeled query that is substantially more stable under distribution shift.
%This neighborhood evidence effectively dilutes confidently wrong single-sample signals and mitigates the brittleness of pointwise confidence gating. However, using global visual embeddings alone for neighborhood construction, while computationally efficient, can be fragile \emph{in the wild}.
Under substantial appearance variation, the top-$k$ list may be dominated by superficial correlations (e.g., background, illumination,
material, or style) rather than semantic agreement, resulting in false neighbors that inject spurious evidence and induce negative transfer.
To address this issue, we incorporate implicit textual semantics through
cross-modal feature fusion, encouraging the neighborhood evidence to rely
less on superficial \emph{visual resemblance} and more on \emph{semantic consistency}.

Specifically, for every $r\in\mathcal{N}(\mathbf{q})$, we extract a global visual embedding
$\mathbf{v}_{g}(r)\in\mathbb{R}^{D}$ using the frozen visual encoder, and obtain an implicit textual semantics $\mathbf{t}(r)\in\mathbb{R}^{D_t}$ using the frozen BLIP-2 model.
The implicit textual semantics is projected into the visual embedding space via a linear mapping
$\tilde{\mathbf{t}}(r)=\mathbf{W}\mathbf{t}(r)\in\mathbb{R}^{D}$.
We then construct a retrieval-augmented representation by fusing the $\ell_2$-normalized visual and textual embeddings:
{\small
\begin{equation}
\mathbf{f}_r
= \frac{1}{2}\left(
\frac{\mathbf{v}_{g}(r)}{\|\mathbf{v}_{g}(r)\|_2}
+
\frac{\tilde{\mathbf{t}}(r)}{\|\tilde{\mathbf{t}}(r)\|_2}
\right)
\in\mathbb{R}^{D}.
\end{equation}
}

This normalization-aware fusion prevents either modality from dominating due to scale mismatch and yields a more semantically consistent neighbor feature. Rather than deriving supervision from a single unlabeled instance, we fuse evidence \emph{non-locally}
across the retrieved neighborhood. We first compute per-neighbor logits with a lightweight classifier
$h:\mathbb{R}^{D}\to\mathbb{R}^{C}$, and then aggregate them to obtain a neighborhood-level prediction for the query:
{\small
\begin{equation}
\bar{\mathbf{h}}(\mathbf{q}) = \frac{1}{K}\sum_{r\in\mathcal{N}(\mathbf{q})} h(\mathbf{f}_r),
\qquad K=|\mathcal{N}(\mathbf{q})|.
\end{equation}
}
% A lightweight MLP classifier $h:\mathbb{R}^{D}\to\mathbb{R}^{C}$ is applied to each fused neighbor feature, and we form a neighborhood-level prediction
% for the query by averaging over retrieved neighbors:
% \begin{equation}
% \bar{\mathbf{h}}(\mathbf{q}) = \frac{1}{K}\sum_{r\in\mathcal{N}(\mathbf{q})} h(\mathbf{f}_r),
% \qquad K=|\mathcal{N}(\mathbf{q})|.
% \end{equation}
We train the retrieval branch with a standard cross-entropy loss between the neighborhood-aggregated logits
$\bar{\mathbf{h}}(\mathbf{q})$ and the ground-truth label $y_{\mathbf{q}}$. Thus, off-class neighbors only affect the aggregated evidence.
By fusing aligned visual--language evidence across the retrieved neighborhood, Stage~I yields a more stable supervisory signal than pointwise confidence-based pseudo-labeling, particularly under distribution shift.
\paragraph{Stage II: Supervised Anchored Tuning.}
In the second stage, we switch to the base branch and continue optimizing the same lightweight classifier $h(\cdot)$ using \emph{only} the labeled data.
For each labeled query image $\mathbf{q}\in\mathcal{D}_\ell$, we extract its global visual embedding
$\mathbf{v}_g(\mathbf{q})\in\mathbb{R}^{D}$ from the frozen visual encoder and feed it into the classifier, which preserves dimensional consistency
with the retrieval-augmented features $\mathbf{f}_r\in\mathbb{R}^{D}$ used in Stage~I.
The base-branch objective is the standard supervised cross-entropy:
{\small
\[
\mathcal{L}_{\text{anchor}}
=\frac{1}{n_\ell}\sum_{(\mathbf{q},y_{\mathbf{q}})\in\mathcal{D}_\ell}
\mathrm{CE}\!\big(y_{\mathbf{q}},\,\mathrm{softmax}(h(\mathbf{v}_g(\mathbf{q})))\big).
\]
}
By refocusing on explicit supervision from labeled data, Stage~II anchors the learned representations to the labeled distribution, suppresses
neighborhood-induced drift, and sharpens class decision boundaries.

\begin{figure*}[t!]
\vspace{-5mm}
\centering
\makebox[\linewidth][c]{%
    \includegraphics[
        width=0.9\linewidth,
        trim=20bp 60bp 20bp 30bp,
        clip
    ]{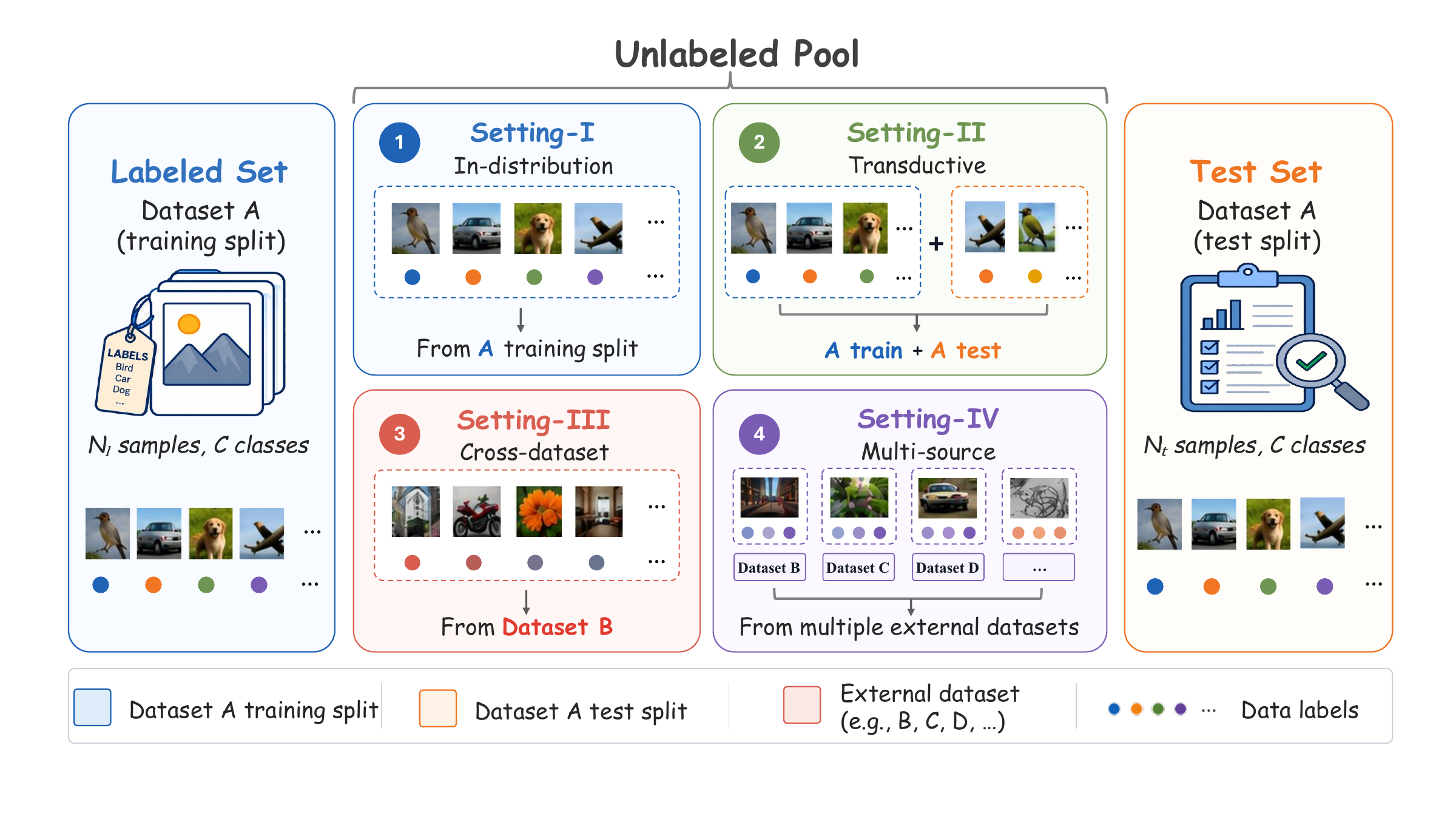}
}
\caption{\textbf{Four Evaluation Protocols.}}
\label{fig:setting}
\vspace{-3mm}
\end{figure*}
\paragraph{Dual-Branch Hybrid Retrieval.}
%\paragraph{Multi-Granularity Neighborhood Retrieval.}
%\paragraph{Multi-Granularity Neighborhood Retrieval.}
To construct a high-quality neighborhood for each labeled query, RAVT integrates
\emph{global semantic retrieval} with \emph{patch-level discriminative ranking},
so that both coarse semantics and fine-grained correspondences are jointly captured.
Given a labeled query image $\mathbf{q}\in\mathcal{D}_\ell$, the global branch performs efficient approximate $k$-NN lookup
in a pre-built index over $\ell_2$-normalized global embeddings $\mathbf{v}_g(\cdot)\in\mathbb{R}^{D}$,
yielding a coarse candidate set $\mathcal{N}_{\mathrm{global}}(\mathbf{q})$.
In parallel, the local branch applies our PatchLex Local Ranker to recover neighbors whose patch-token patterns align with the query beyond what
pooled global features can reliably capture, producing $\mathcal{N}_{\mathrm{local}}(\mathbf{q})$.
The final neighborhood is formed by
$\mathcal{N}(\mathbf{q})=
[\mathcal{N}_{\mathrm{global}}(\mathbf{q}),
\mathcal{N}_{\mathrm{local}}(\mathbf{q})]$,
with $K=|\mathcal{N}(\mathbf{q})|$.
This complementary design %mitigates the brittleness of purely global top-$k$ retrieval under cross-domain appearance variations and 
provides a more reliable evidence pool for subsequent alignment and neighborhood aggregation. $\mathcal{N}{\mathrm{global}}(\mathbf{q})$ and $\mathcal{N}{\mathrm{local}}(\mathbf{q})$ can naturally overlap, this overlap effectively upweights such “consensus” neighbors in the merged neighborhood.

PatchLex adapts BM25-style lexical ranking to patch tokens.
For any image $\mathbf{x}$, a frozen encoder extracts local patch tokens $\mathbf{T}(\mathbf{x})\in\mathbb{R}^{L\times D}$.
We discretize the unlabeled token space by stacking $\{\mathbf{T}(\mathbf{x})\mid \mathbf{x}\in\mathcal{D}_u\}$ into
$\mathbf{T}(\mathcal{D}_u)\in\mathbb{R}^{(N_uL)\times D}$ and running MiniBatchKMeans~\cite{sculley2010web} to obtain $M$ prototypes
$\mathcal{V}=\{\mathbf{c}_m\}_{m=1}^{M}$, which serve as \emph{visual words}~\cite{sivic2003video}.

Each token $\mathbf{T}(\mathbf{x})_l$ is assigned to its nearest
prototype $a_l\in\{1,\dots,M\}$, yielding a Bag-of-Words (BoW)
vector $\mathbf{b}(\mathbf{x})\in\mathbb{N}^{M}$~\cite{gabriela2004visual}:
\begin{equation*}
\small
b_m(\mathbf{x})
=
\sum_{l=1}^{L}\mathbf{1}[a_l=m],
\qquad
|\mathbf{x}|
=
\sum_{m=1}^{M}b_m(\mathbf{x})
=
L.
\end{equation*}
We compute frequency and IDF~\cite{robertson1995okapi} over
$\mathcal{D}_u$ as
$\mathrm{df}_m=\sum_{\mathbf{x}\in\mathcal{D}_u}
\mathbf{1}[b_m(\mathbf{x})>0]$
and
$\mathrm{IDF}_m=
\log\!\left(
\tfrac{N_u-\mathrm{df}_m+0.5}
{\mathrm{df}_m+0.5}+1
\right)$.
% Since every image contains the same number $L$ of patch tokens,
% the BM25 length-normalization term reduces to one. 
For a query $\mathbf{q}$ and an unlabeled candidate
$\mathbf{d}\in\mathcal{D}_u$, PatchLex ranks candidates by
$S_{\mathrm{lex}}(\mathbf{q},\mathbf{d})$ and retrieves the
top-$k_{\mathrm{local}}$ neighbors:
\begin{equation*}
\small
S_{\mathrm{lex}}(\mathbf{q},\mathbf{d})
=
\sum_{m:b_m(\mathbf{q})>0}
\mathrm{IDF}_m
\tfrac{b_m(\mathbf{d})(k_{\mathrm{lex}}+1)}
{b_m(\mathbf{d})+k_{\mathrm{lex}}},
\quad
\end{equation*}
\begin{equation*}
\mathcal{N}_{\mathrm{local}}(\mathbf{q})
=
\operatorname{TopK}_{k_{\mathrm{local}}}
\{S_{\mathrm{lex}}(\mathbf{q},\mathbf{d}):\mathbf{d}\in\mathcal{D}_u\}.
\end{equation*}

\section{Experiments}
\subsection{Setup and Details}\label{sec:settings}
As illustrated in Fig.~\ref{fig:setting}, we evaluate RAVT under four progressively challenging semi-supervised settings for robustness and generalization. \textbf{Setting-I (in-distribution)} follows the standard protocol, using labeled(with $N_{\text{labeled}}$ samples across $C$ classes) and unlabeled data from the same training split, providing an i.i.d. baseline. \textbf{Setting-II (transductive~\cite{chapelle2006discussion})} adds test images to the unlabeled pool while keeping the labeled set unchanged, allowing access to unlabeled test images during training. \textbf{Setting-III (cross-dataset)} introduces single-source distribution shift by sourcing unlabeled data from an independent external dataset, creating substantial statistical and semantic mismatch. Finally, \textbf{Setting-IV (multi-source)} aggregates multiple external datasets into a diverse unlabeled pool, yielding heterogeneous distributions that better reflect real-world in-the-wild deployments. All settings use a test set from the same dataset as the labeled set.

We optimize learnable modules with AdamW (lr $1{\times}10^{-3}$, wd $1{\times}10^{-4}$) under a cosine schedule. PatchLex uses 196 ViT patch tokens, excluding \texttt{[CLS]}. We build a MiniBatchKMeans visual-word codebook with $M{=}1{,}000$ prototypes and use $k_{\text{lex}}{=}1.5$. For neighborhoods, we use $K=26$ by default, split evenly between global and PatchLex retrieval ($K/2$) without deduplication.

\subsection{Compared with State-of-The-Art Methods}

\begin{table*}[!htb]
\vspace{-5mm}
\centering
\caption{\textbf{Comparison with state-of-the-art under increasing distribution shift.} The best and second-best results in each setting are highlighted in \textcolor{red}{red} and \textcolor{blue}{blue}. Setting-I: in-distribution, Setting-II: transductive, Setting-III: cross-dataset, Setting-IV: multi-source.}
\label{tab:sota}
\vspace{-1mm}

\resizebox{\textwidth}{!}{%
\begin{tabular}{@{}l|c|cccc|cccc@{}}
\toprule
                                  & & \multicolumn{4}{c|}{\textbf{CIFAR-10}}                                                                                   & \multicolumn{4}{c}{\textbf{CIFAR-100}}                                                                                    \\ \cmidrule(l){3-10} 
\multirow{-2}{*}{\textbf{Method}} & \multirow{-2}{*}{\textbf{Backbone}}  & \textbf{Setting-I}            & \textbf{Setting-II}            & \textbf{Setting-III}            & \textbf{Setting-IV}            & \textbf{Setting-I}            & \textbf{Setting-II}            & \textbf{Setting-III}            & \textbf{Setting-IV}            \\ \midrule

Labeled Only & \multirow{7}{*}{\textbf{ViT}} & \multicolumn{4}{c|}{75.78} & \multicolumn{4}{c}{49.90} \\ \cmidrule{3-10}
MixMatch~\cite{berthelot2019mixmatch}       & & 63.81 & 68.84 & 60.31 & 51.63 & 32.41 & 30.85 & 22.36 & 27.60 \\
ReMixMatch~\cite{berthelot2019remixmatch}   & & 90.12 & 94.30 & 58.63 & 57.41 & 57.25 & 56.83 & 41.77 & 46.60 \\
FixMatch~\cite{sohn2020fixmatch}            & & 92.53 & 85.19 & 75.29 & 63.65 & 53.58 & 54.58 & 51.75 & 53.25 \\
FlexMatch~\cite{zhang2021flexmatch}         & & 95.03 & 91.44 & 69.56 & 65.72 & 60.06 & 59.90 & 47.28 & 50.70 \\
FreeMatch~\cite{wang2022freematch}          & & 95.10 & 95.95 & 74.02 & 77.33 & 62.02 & 61.14 & 45.64 & 50.66 \\
SoftMatch~\cite{chen2023softmatch}          & & 94.90 & 95.05 & 70.90 & 73.49 & 62.13 & 61.61 & 46.91 & 54.29 \\ 
\rowcolor[HTML]{DEEAF6}
RAVT                                          & & 92.25 & 92.73 & 87.71 & 83.63 & 61.79 & 61.36 & 58.72 & 57.47 \\ 
\midrule

Labeled Only & \multirow{12}{*}{\textbf{ALBEF}} & \multicolumn{4}{c|}{79.72} & \multicolumn{4}{c}{50.04} \\ \cmidrule{3-10}
FixMatch~\cite{sohn2020fixmatch}            & & 93.96 & 88.47 & 75.81 & 73.43 & 54.60 & 54.47 & 53.69 & 54.93 \\
FlexMatch~\cite{zhang2021flexmatch}         & & 95.11 & 93.27 & 73.69 & 72.41 & 60.54 & 60.28 & 48.96 & 50.74 \\
FreeMatch~\cite{wang2022freematch}          & & 95.19 &  96.07 & 79.91 & 80.15 & 62.33 & 62.26 & 50.84 & 50.57 \\
SoftMatch~\cite{chen2023softmatch}          & & 95.04 & 95.13 & 79.84 & 77.05 & 61.41 & 61.31 & 50.60 & 53.78 \\
A2RCMatch~\citep{MOHAMMADI2026123735}      & & {\color[HTML]{3531FF} 95.46} & 95.98 & 78.15 & 76.87 & 62.18 & 61.32 & 49.44 & 53.12 \\
\rowcolor[HTML]{DEEAF6}
RAVT                                         & & 93.02 & 93.90 & 90.19 & 87.17 & 62.50 & 62.43 & 61.60 & 59.24 \\ \cmidrule{3-10}

RAVT + FixMatch                              & & 93.71 & 94.46 & 90.96 & 86.64 & 66.35 & 64.96 & {\color[HTML]{FE0000} 62.37} & 60.60 \\
RAVT + FlexMatch                             & & 95.25 & 94.69 & 89.44 & 85.26 & 67.04 & 66.42 & 61.45 & 59.94 \\
RAVT + FreeMatch                             & &  95.33 & {\color[HTML]{FE0000} 96.47} & {\color[HTML]{FE0000} 91.52} & {\color[HTML]{FE0000} 87.99} & {\color[HTML]{FE0000} 69.61} & 67.93 & 61.83 & {\color[HTML]{FE0000} 60.94} \\
RAVT + SoftMatch                             & & 94.97 & 95.06 & {\color[HTML]{3531FF} 91.28} & {\color[HTML]{3531FF} 87.49} & 69.33 &{\color[HTML]{3531FF} 68.04} & {\color[HTML]{3531FF} 62.15} & {\color[HTML]{3531FF} 60.84} \\
RAVT + A2RCMatch                            & & {\color[HTML]{FE0000} 95.69} & {\color[HTML]{3531FF} 96.25} & 90.74 & 87.21 & {\color[HTML]{3531FF} 69.53} & {\color[HTML]{FE0000} 68.37} & 61.89 & 60.65 \\
\bottomrule
\end{tabular}%
}
%\vspace{-3mm}
\end{table*}
\paragraph{RAVT Excels in Extreme Distribution Shift Regimes.}
As summarized in Table~\ref{tab:sota}, we evaluate RAVT under progressively increasing domain mismatch using CIFAR-10 and CIFAR-100~\cite{krizhevsky2009learning} as labeled anchors, with 4 labeled images per class. Setting-III introduces 100k cross-dataset unlabeled images from STL-10~\cite{coates2011analysis}, while Setting-IV uses a heterogeneous 100k-image pool from Caltech-101~\cite{fei2004learning}, ImageNet~\cite{deng2009imagenet}, iNaturalist~\cite{van2018inaturalist}, STL-10, and CIFAR-10/100. We compare RAVT with representative and recent SOTA SSL methods. RAVT shows clear advantages under severe distribution shift: on CIFAR-10, it achieves 90.19\% vs.~79.91\% in Setting-III and 87.17\% vs.~80.15\% in Setting-IV, with similar trends on CIFAR-100. In near-i.i.d. regimes (Setting-I/II), pseudo-labeling methods remain highly competitive, while combining pseudo-labeling with RAVT achieves the strongest overall performance, together demonstrating the complementarity between RAVT and standard SSL techniques. These gains are also consistent across different backbones (e.g., ViT and ALBEF), indicating that RAVT generalizes beyond a specific architecture.

\begin{figure}[t!]
\centerline{\includegraphics[width=\linewidth]{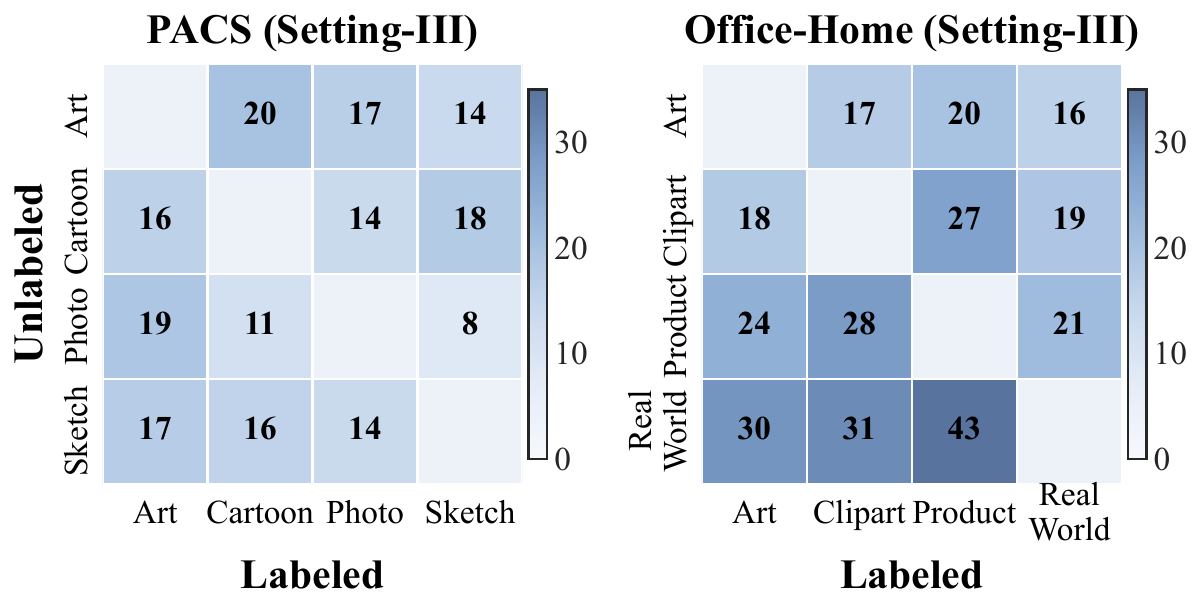}}
%\vspace{-3mm}
\caption{\textbf{Closed-Loop Validation on PACS and Office-Home (Setting-III).}
Heatmaps illustrating the accuracy improvement (\%) of RAVT over the pseudo-labeling method for each labeled (x-axis) and unlabeled (y-axis) domain pair.}
\label{fig:Cross-domain(Setting 3)}
\vspace{-3mm}
\end{figure}
\begin{figure}[t!]
\centerline{\includegraphics[width=\linewidth]{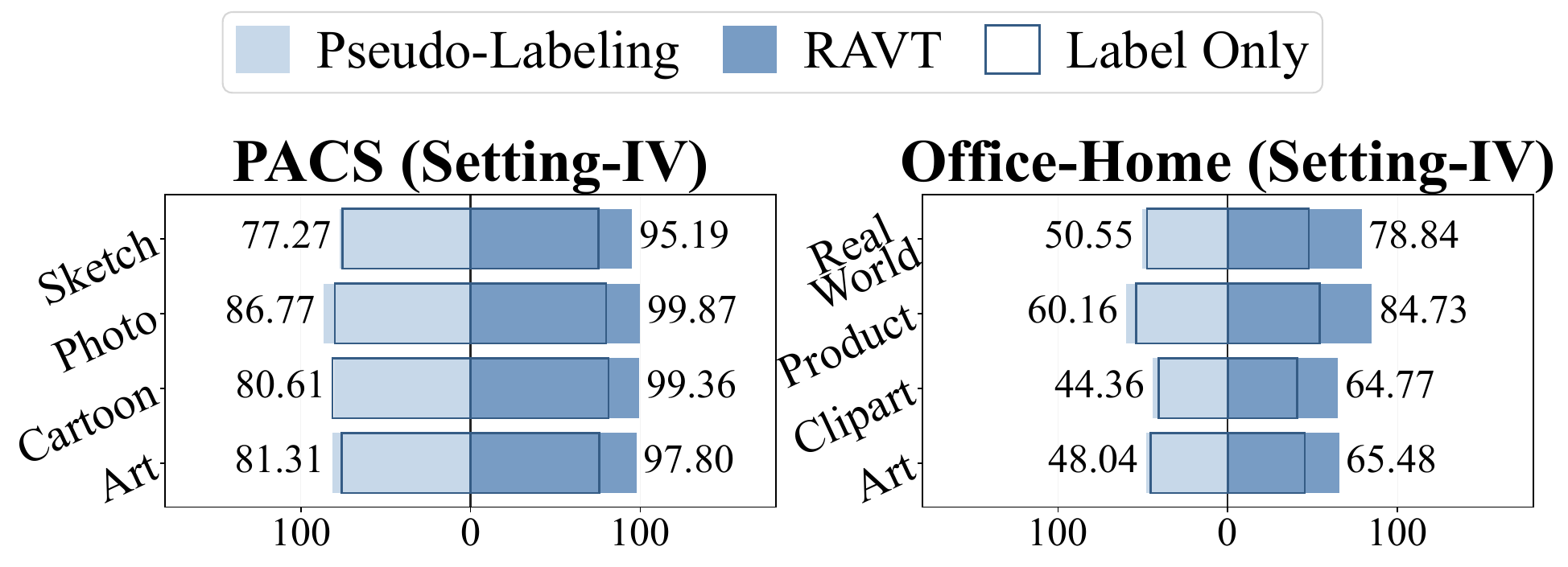}}
%\vspace{-2mm}
\caption{\textbf{Multi-source results on PACS and Office-Home (Setting-IV).} One domain is used as the labeled anchor (4 shots/class) while the remaining domains are merged into a unlabeled pool.}
\vspace{-5mm}
\label{fig:Cross-domain(Setting 4)}\end{figure}
\paragraph{Closed-Loop Validation under Distribution Shift.}
To further explore the robustness to unlabeled-domain shift, we perform \emph{closed-loop} evaluations on PACS~\cite{li2017deeper} and Office-Home~\cite{venkateswara2017deep}, where the test domain is kept aligned with the labeled domain. In \textbf{Setting-III}, we cycle each domain as the labeled anchor and pair it with each remaining domain as the unlabeled set, yielding 12 cyclic combinations (Fig.~\ref{fig:Cross-domain(Setting 3)}). RAVT consistently outperforms pseudo-labeling baseline (SoftMatch), with average gains of \textbf{+15.33\%}/\textbf{+24.5\%} on PACS/Office-Home, demonstrating reliable exploitation of out-of-domain unlabeled data for in-domain recognition. We further strengthen this protocol in \textbf{Setting-IV} (multi-source mismatch) by merging all remaining domains into a heterogeneous unlabeled mixture for each labeled anchor (Fig.~\ref{fig:Cross-domain(Setting 4)}). Despite the increased heterogeneity, RAVT still improves over PL by \textbf{+16.57\%}/\textbf{+22.68\%}. These results indicate that pseudo-labeling becomes brittle when the unlabeled pool is simultaneously mixed and shifted, whereas RAVT remains robust by grounding learning in \emph{neighborhood-level evidence} rather than pointwise confidence-threshold decisions.
% To evaluate robustness to unlabeled-domain shift, we perform \emph{closed-loop} evaluations on PACS~\cite{li2017deeper} and Office-Home~\cite{venkateswara2017deep}, where the test domain matches the labeled domain.In Setting-III, each domain serves as the labeled anchor and pairs with each remaining domain as unlabeled data, yielding 12 cycles (Fig.~\ref{fig:Cross-domain(Setting 3)}). RAVT consistently outperforms pseudo-labeling (PL), with average gains of \textbf{+15.33\%}/\textbf{+24.5\%} on PACS/Office-Home. In \textbf{Setting-IV}, the remaining domains are merged into an heterogeneous unlabeled pool for each labeled anchor (Fig.~\ref{fig:Cross-domain(Setting 4)}), where RAVT still improves over PL by \textbf{+16.57\%}/\textbf{+22.68\%}.
% We further compare RAVT with PL on DTD, SUN397, RESISC45, Retinopathy, CLEVR-C, and KITTI, where RAVT performs better in most Setting-III pairs and across Setting-IV labeled targets (Fig.~\ref{fig:diverse_datasets}). These results show that retrieval-backed, neighborhood-level supervision remains robust under diverse domain mismatch.

% \input{tables/diverse_dataset_comparison_setting3}
% \input{tables/diverse_dataset_comparison_setting4}

\subsection{Ablation Study}
\paragraph{The Impact of Different Components.}
We explore RAVT via ablations on (i) the neighborhood retrieval and (ii) the two-stage protocol, isolating the effect of each design choice as follows.
\noindent{\ding{202} Stage I \textit{vs.} Stage II.} Table~\ref{tab:stage} shows that Stage I alone already achieves 50.82\% on Tiny-ImageNet-200~\cite{deng2009imagenet} (4-shot/class), while Stage II alone drops to 39.95\%, indicating that robustness to shifted unlabeled data mainly comes from retrieval-augmented alignment. Combining both stages yields the best accuracy (52.64\%), improving over Stage I by +1.82\%, confirming that Stage II complements Stage I by re-anchoring to clean supervision and sharpening the decision boundary.
\begin{table}[t]
\centering
\caption{\textbf{Ablation on training protocol. (Tiny-ImageNet-200)}.}
\vspace{-1mm}
\label{tab:stage}
\large % or \normalsize / \Large

\begin{adjustbox}{max width=0.9\linewidth}
\begin{tabular}{c|c|c|c}
\hline
\diagbox[width=10em,height=2.4em]{\textbf{Ablations}}{\textbf{Components}} &
\makecell{\textbf{Stage I}} &
\makecell{\textbf{Stage II}} &
\textbf{Acc. (\%)} $\uparrow$\\ \midrule

\textbf{exp-I} ({Stage II only})  & \xmark & \cmark & 39.95 \\ 
\midrule
\textbf{exp-II} ({Stage I only}) & \cmark & \xmark & 50.82 \\
\midrule
\textbf{exp-III} (Stage I + II)  & \cmark & \cmark & \textbf{52.64} \\
\bottomrule
\end{tabular}
\end{adjustbox}
%\vspace{-3mm}
\end{table}

\noindent{\ding{203} Global Visual Embeddings (\textbf{GVE}) \textit{vs.} Implicit Textual Semantics (\textbf{ITS}).}
Table~\ref{tab:image_or_text_feature} shows that both modalities improve Tiny-ImageNet-200, with \textbf{ITS} contributing more than \textbf{GVE}. From the no-feature baseline (39.95\%), \textbf{GVE}-only reaches 46.79\%, \textbf{ITS}-only reaches 51.18\%, and their combination achieves the best result of 52.64\%. This indicates that textual semantics provides stronger robustness under mismatch, while visual embeddings offer complementary cues. Since neither modality alone matches the full model, the improvement is not simply due to an auxiliary encoder. To further isolate the effect of BLIP-2, Table~\ref{tab:blip_fair_comparison} equips the compared SSL baselines with the same BLIP-2 feature support; RAVT still outperforms them under in-the-wild mismatch, confirming that the main gain comes from evidence-backed neighborhood construction rather than merely using BLIP-2.
\begin{table}[t]
\centering
\caption{\textbf{Ablation on feature modalities (Tiny-ImageNet-200).} The effect of \textbf{GVE} (global visual embeddings) and \textbf{ITS} (implicit textual semantics) for neighborhood construction and alignment.}%
\vspace{-1mm}
\label{tab:image_or_text_feature}
\large % or \normalsize / \Large
\setlength{\tabcolsep}{6pt}

\begin{adjustbox}{max width=0.9\linewidth}
\begin{tabular}{l|c|c|c}
\toprule
\diagbox[width=10em,height=2em]{\textbf{Ablations}}{\textbf{Components}} &
\makecell{\textbf{GVE}} &
\makecell{\textbf{ITS}} &
\textbf{Acc. (\%)} $\uparrow$ \\
% \hline
% \textbf{exp-I}  & \xmark & \xmark & 39.95 \\
% \hline
% \textbf{exp-II} & \cmark & \xmark & 46.79 \\
% \hline
% \textbf{exp-III}  & \xmark & \cmark & 51.18 \\
% \hline
% \textbf{exp-IV}  & \cmark & \cmark & 52.64 \\
% \hline
\midrule
\textbf{exp-I} (Baseline) & \xmark & \xmark & 39.95 \\ \midrule
\textbf{exp-II} (GVE only)        & \cmark & \xmark & 46.79 (\color{red}{+6.84\%}) \\ \midrule
\textbf{exp-III} (ITS only)        & \xmark & \cmark & 51.18 (\color{red}{+11.23\%})\\ \midrule
\textbf{exp-IV} (GVE + ITS)       & \cmark & \cmark & \textbf{52.64} (\color{red}{+12.69\%}) \\
\bottomrule
\end{tabular}
\end{adjustbox}
%\vspace{-3mm}
\end{table}

\begin{table*}[t]
\vspace{-6mm}
\centering
\caption{\textbf{Effect of BLIP-2 support.}
Accuracies after equipping SSL baselines with BLIP-2; parentheses show gains over ViT baselines. RAVT remains stronger under distribution mismatch.}
\vspace{-1mm}
% \caption{\textbf{Effect of BLIP-2 support.}
% Values are accuracies after equipping SSL baselines with BLIP-2; numbers in parentheses denote gains over the corresponding ViT baselines in Table~\ref{tab:sota}. RAVT remains stronger, especially under distribution mismatch.}
\label{tab:blip_fair_comparison}

\scriptsize
\setlength{\tabcolsep}{1.0pt}
\renewcommand{\arraystretch}{0.92}
\newcommand{\gain}[2]{\mbox{#1\,{\color{red}\scriptsize(+#2)}}}

\resizebox{0.95\textwidth}{!}{
\begin{tabular}{l|cccc|cccc}
\toprule
& \multicolumn{4}{c|}{\textbf{CIFAR-10}} 
& \multicolumn{4}{c}{\textbf{CIFAR-100}} \\
\cmidrule(lr){2-5}\cmidrule(l){6-9}
\textbf{Method}
& \textbf{Setting-I} & \textbf{Setting-II} & \textbf{Setting-III} & \textbf{Setting-IV}
& \textbf{Setting-I} & \textbf{Setting-II} & \textbf{Setting-III} & \textbf{Setting-IV} \\
\midrule

\multicolumn{9}{c}{\textit{SSL baselines equipped with BLIP-2}} \\
FixMatch  
& \gain{92.81}{0.28} & \gain{85.64}{0.45} & \gain{77.31}{2.02} & \gain{64.22}{0.57}
& \gain{54.00}{0.42} & \gain{54.92}{0.34} & \gain{52.01}{0.26} & \gain{54.02}{0.77} \\
FlexMatch 
& \gain{95.18}{0.15} & \gain{91.76}{0.32} & \gain{71.42}{1.86} & \gain{65.98}{0.26}
& \gain{60.32}{0.26} & \gain{60.27}{0.37} & \gain{48.82}{1.54} & \gain{50.73}{0.03} \\
FreeMatch 
& \gain{95.22}{0.12} & \gain{95.98}{0.03} & \gain{74.69}{0.67} & \gain{78.46}{1.13}
& \gain{62.24}{0.22} & \gain{61.45}{0.31} & \gain{47.08}{1.44} & \gain{51.44}{0.78} \\
SoftMatch 
& \gain{94.98}{0.08} & \gain{95.24}{0.19} & \gain{71.41}{0.51} & \gain{73.85}{0.36}
& \gain{62.31}{0.18} & \gain{61.88}{0.27} & \gain{47.03}{0.12} & \gain{54.87}{0.58} \\
\midrule

\multicolumn{9}{c}{\textit{RAVT with BLIP-2 support}} \\
\textbf{RAVT}
& 92.25 & 92.73 & 87.71 & 83.63
& 61.79 & 61.36 & 58.72 & 57.47 \\
RAVT + FixMatch
& 93.17 & 92.84 & 86.53 & 82.26
& 62.71 & 62.08 & 57.34 & 56.19 \\
RAVT + FlexMatch
& 94.22 & 93.51 & 85.86 & 81.33
& 63.85 & 62.74 & 56.62 & 56.48 \\
RAVT + FreeMatch
& 94.73 & 95.14 & 88.07 & 83.82
& 64.67 & 63.92 & 59.13 & 57.81 \\
RAVT + SoftMatch
& \textbf{95.28} & \textbf{95.43} & \textbf{89.26} & \textbf{85.17}
& \textbf{66.24} & \textbf{65.73} & \textbf{60.45} & \textbf{58.82} \\
\bottomrule
\end{tabular}
}
\vspace{-5mm}
\end{table*}
\noindent{\ding{204} Global Semantic Retrieval (\textbf{GSR}) \textit{vs.} PatchLex Local Ranker (\textbf{PLR}).}
Table~\ref{tab:retrieval_methods} shows that retrieval quality is crucial on CIFAR-10/100. From the random-indexing baseline (77.38\%/47.53\%), \textbf{GSR} gains +10.06/+14.07\% and \textbf{PLR} +13.98/+14.44\%, showing patch-level ranking better suppresses appearance-driven false neighbors. The hybrid \textbf{GSR}+\textbf{PLR} performs best, improving over the baseline by +15.64/+14.97\% and the stronger single branch by +1.66/+0.53\%, confirming that global recall and local discrimination are complementary for building reliable neighborhoods under shift.
\begin{table}[t]
\centering
\caption{\textbf{Hybrid retrieval ablation on
CIFAR-10/100.} GSR: Global Semantic Retrieval;
PLR: PatchLex Local Ranker.}
\vspace{-1mm}
\label{tab:retrieval_methods}
\large 

\begin{adjustbox}{max width=0.9\linewidth}
\begin{tabular}{l|c|c|c|c}
\toprule
\diagbox[width=10em,height=2.4em]{\textbf{Ablations}}{\textbf{Components}} &
\makecell{\textbf{GSR}} &
\makecell{\textbf{PLR}} &
\textbf{CIFAR-10}  & \textbf{CIFAR-100}  \\

\midrule
\textbf{exp-I} (Baseline)   & \xmark & \xmark & $77.38$ & $47.53$ \\
\midrule
\textbf{exp-II} (GSR only)  & \cmark & \xmark & $87.44$ & $61.60$ \\
\midrule
\textbf{exp-III} (PLR only) & \xmark & \cmark & $91.36$ & $61.97$ \\
\midrule
\textbf{exp-IV} (GSR + PLR)  & \cmark & \cmark & \textbf{$93.02$} & \textbf{$62.50$} \\
\bottomrule
\end{tabular}
\end{adjustbox}
% \vspace{-2mm}
\end{table}
\paragraph{RAVT under Varying Unlabeled Capacity and Diversity.}
We study RAVT against the strongest pseudo-labeling baseline along unlabeled volume ($N_u$) and category diversity ($C_u$). Caltech-101 and CIFAR-100 serve as 4-shot/class labeled anchors, while the unlabeled pool is uniformly sampled from DTD~\cite{cimpoi2014describing}, Flowers102~\cite{nilsback2008automated}, Pets~\cite{parkhi2012cats}, SVHN~\cite{netzer2011reading}, and SUN397~\cite{xiao2010sun}, with categories and per-category sample counts balanced across sources.
\begin{figure}[t!]
\centerline{\includegraphics[width=\linewidth]{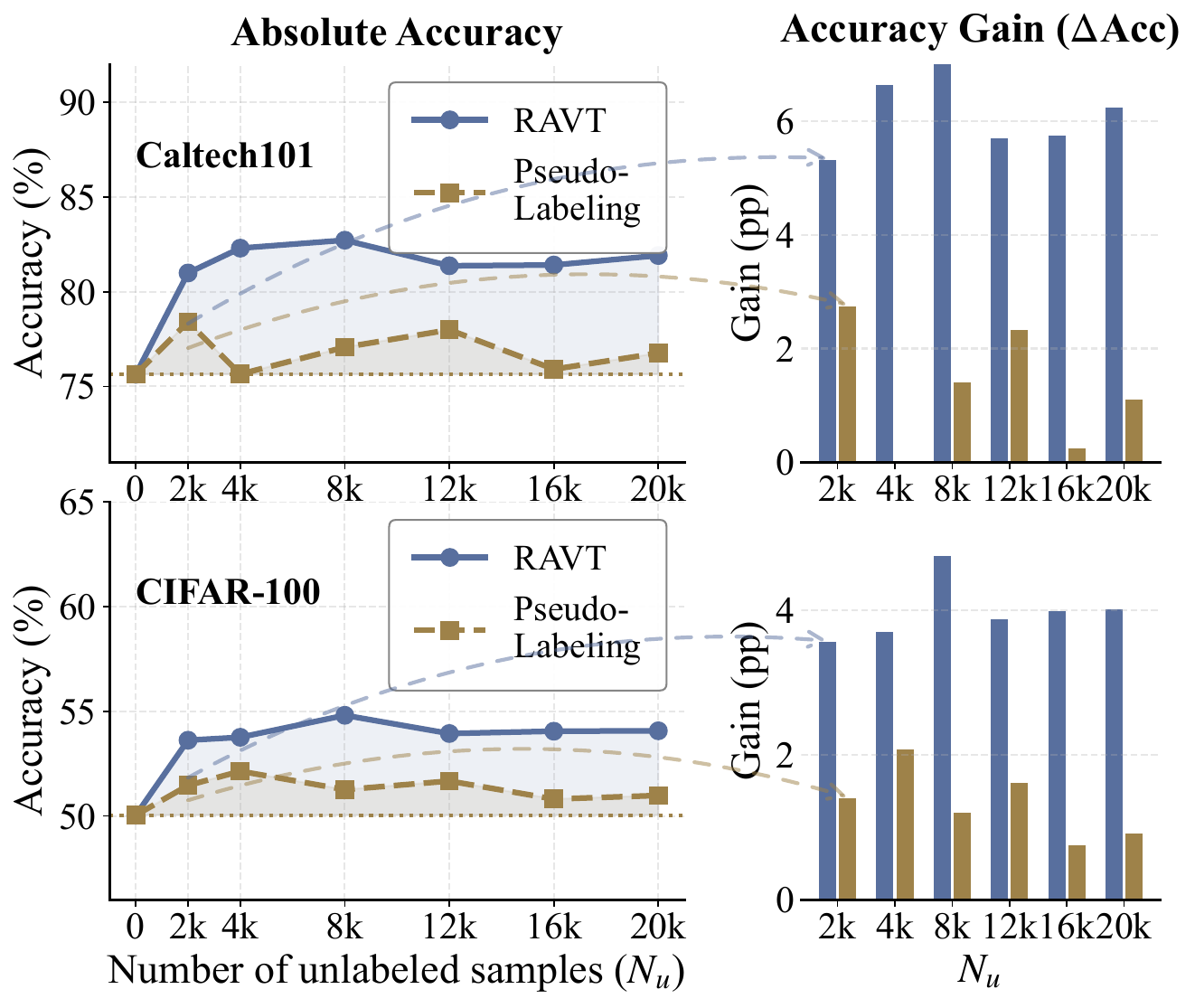}}
%\vspace{-2mm}
\caption{\textbf{Varying Number of Unlabeled Samples.}
With fixed diversity $C_u=200$, we plot absolute accuracy (\textbf{Left}) and accuracy gain over the baseline (\textbf{Right}) as $N_u$ varies. Labeled domains: Caltech101 (Top), CIFAR-100 (Bottom).}
\label{fig:ablation_unlabeled_Number}
\vspace{-7mm}
\end{figure}
\noindent{\ding{202} Varying Number of Unlabeled Samples.}
To isolate unlabeled \emph{volume}, we fix $C_u{=}200$ and vary $N_u \in \{0,2\text{k},4\text{k},8\text{k},12\text{k},16\text{k},20\text{k}\}$.
Fig.~\ref{fig:ablation_unlabeled_Number} reports accuracy (left) and gain over the $N_u{=}0$ baseline (right) on Caltech101 and CIFAR-100.
Across budgets, \textbf{RAVT scales more favorably with $N_u$}: on Caltech101 it sustains \textbf{$\sim$5--7\%} gains, while pseudo-labeling peaks at \textbf{$\sim$2--3\%} and saturates; on CIFAR-100, RAVT maintains \textbf{$\sim$3--5\%} gains whereas pseudo-labeling offers only \textbf{$\leq$2\%} and diminishes as $N_u$ grows.
This reflects a mechanistic difference: pseudo-labeling accumulates calibration-sensitive noisy labels under mismatch, whereas higher $N_u$ gives RAVT denser retrieval neighborhoods and stronger neighborhood-level evidence aggregation, yielding stable improvements.

\begin{figure}[t!]
\vspace{-3mm}
\centerline{\includegraphics[width=\linewidth]{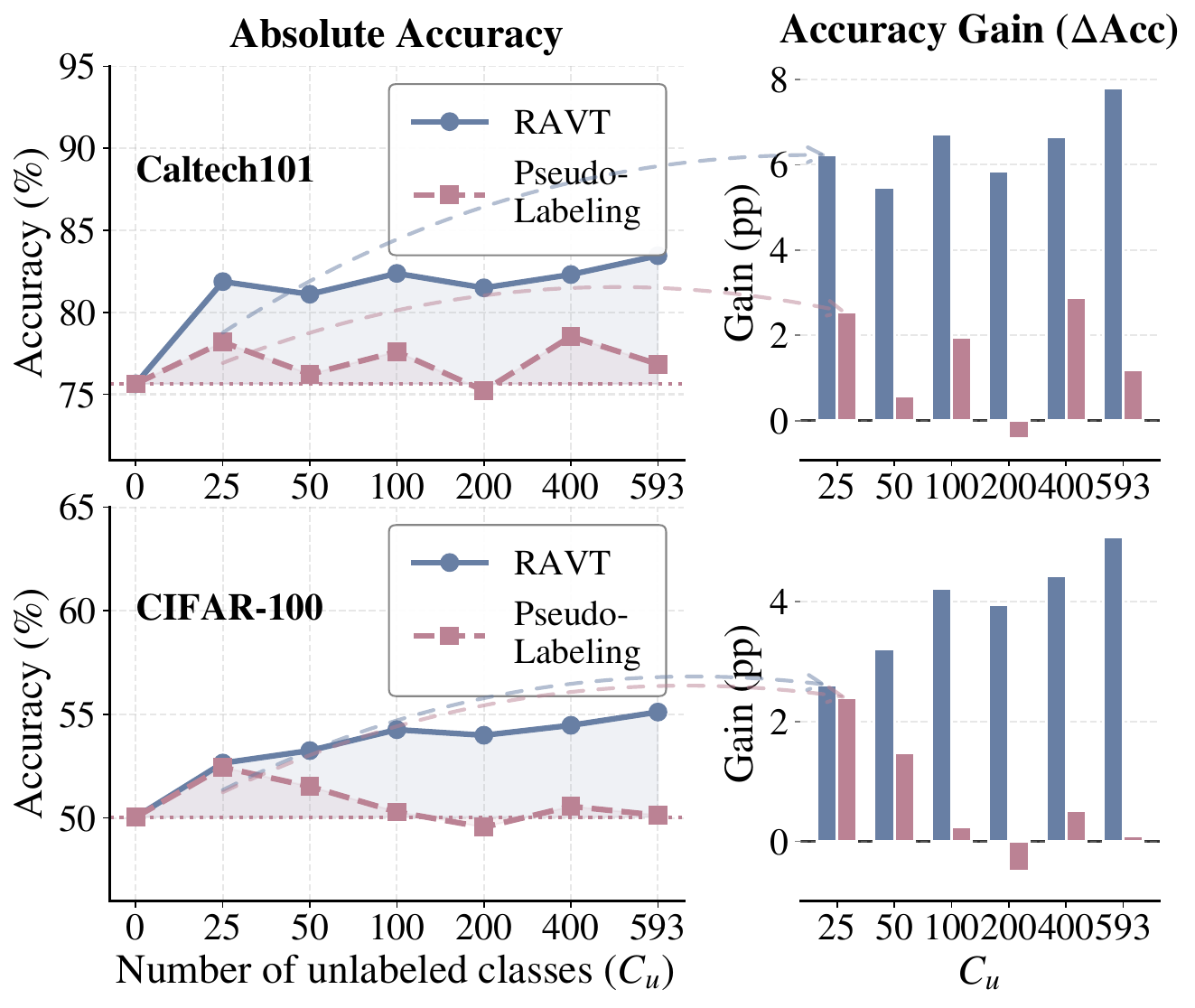}}
%\vspace{-2mm}
\caption{\textbf{Varying Categories of Unlabeled Samples.} With fixed budget $N_u=8\text{k}$, we plot absolute accuracy (\textbf{Left}) and accuracy gain (\textbf{Right}) as $C_u$ varies ($C_u=593$: full category set). Labeled domains: Caltech101 (Top), CIFAR-100 (Bottom).}
\label{fig:ablation_class_num}
\vspace{-6mm}
\end{figure}
\noindent{\ding{203} Varying Categories of Unlabeled Samples.}
To study unlabeled \emph{diversity}, we fix $N_u{=}8\text{k}$ and vary $C_u \in \{25,50,100,200,400,593\}$ (593: full category set).
Fig.~\ref{fig:ablation_class_num} shows a clear divergence as $C_u$ grows: pseudo-labeling quickly plateaus, reflecting the brittleness of confidence-based supervision as the unlabeled space becomes increasingly open and disjoint from the labeled classes, where open-set noise and miscalibration accumulate.
In contrast, \textbf{RAVT improves steadily with increasing $C_u$}, indicating stronger tolerance to diverse mixtures.
By grounding learning in \emph{retrieval neighborhoods} and aggregating evidence non-locally, RAVT exploits additional categories as transferable primitives while suppressing spurious signals from heterogeneous unlabeled data.

\paragraph{Robustness to Long-Tailed Unlabeled Data.}
% in preamble (recommended)
% \usepackage{booktabs}
% \usepackage{graphicx}

\begin{table}[t]
\vspace{1mm}
\centering
\caption{\textbf{}Accuracy comparison under Long-Tailed Unlabeled Data settings (Imbalance Factor = 100)}%
\vspace{-1mm}
\label{tab:long_tail}
\small
\resizebox{0.95\columnwidth}{!}{%
\begin{tabular}{l|c|c|c}
\toprule
\textbf{Methods} & \textbf{CIFAR-10-LT} & \textbf{CIFAR-100-LT} & \textbf{Tiny-ImageNet-LT} \\
\midrule
Labeled Only & 79.72 & 50.04 & 39.95 \\ \midrule
FreeMatch & 88.75 & 58.46 & 46.77 \\\midrule
SoftMatch & 87.93 & 56.79 & 46.42 \\\midrule
\textbf{RAVT }     & \textbf{92.27} & \textbf{59.65} & \textbf{50.73} \\
\bottomrule
\end{tabular}}
%\vspace{-4mm}
\end{table}
We test robustness to unlabeled class imbalance with balanced labeled/test splits and a long-tailed unlabeled pool ($\mathrm{IF}{=}100$). As shown in Table~\ref{tab:long_tail}, RAVT is best across all benchmarks: outperforming SoftMatch by \textbf{+4.34/+2.86/+4.31\%} and FreeMatch by \textbf{+3.52/+1.19/+3.96\%} on CIFAR-10/100-LT and Tiny-ImageNet-LT, respectively. These results show that RAVT is more resilient to unlabeled long-tail shifts, where confidence-based pseudo-labeling tends to be biased toward head classes.

\begin{table}[t]
% \vspace{-4mm}
\centering
\caption{Per-image runtime (ms) across
unlabeled pool sizes $N_u$.}
\label{tab:time_cost}
\vspace{-1mm}
\resizebox{0.95\linewidth}{!}{%
\begin{tabular}{c|l|cccc}
\toprule
\textbf{Stage}
& \textbf{Method}
& \textbf{2k}
& \textbf{4k}
& \textbf{8k}
& \textbf{100k} \\
\midrule
\multirow{2}{*}{\textbf{Offline}}
& RAVT
& 41.71 & 52.14 & 81.07 & 149.50 \\
& RAVT + PQ
& 32.14 & 38.65 & 56.82 & 99.34 \\
\midrule
\textbf{Inference}
& RAVT
& 4.68 & 4.68 & 4.68 & 4.68 \\
\midrule
\multirow{7}{*}{\textbf{Training}}
& RAVT
& 10.44 & 12.36 & 15.75 & 24.08 \\
& RAVT + PQ
& 9.63 & 11.24 & 14.12 & 21.19 \\
& RAVT + Async
& 7.12 & 7.81 & 8.64 & 11.39 \\
& RAVT + PQ + Async
& \textbf{6.68} & \textbf{7.24} & \textbf{7.96} & 10.17 \\
& FlexMatch
& 8.29 & 8.29 & 8.29 & \textbf{8.29} \\
& FreeMatch
& 8.34 & 8.34 & 8.34 & 8.34 \\
& SoftMatch
& 8.40 & 8.40 & 8.40 & 8.40 \\
\bottomrule
\end{tabular}%
}
\vspace{-5mm}
\end{table}
\paragraph{Training Overhead with Zero Inference Cost.}
Table~\ref{tab:time_cost} reports RAVT's per-image runtime across unlabeled pool sizes. RAVT incurs a one-time \emph{offline} database construction cost that grows with $N_u$ but is reduced by product quantization (PQ). During \emph{training}, PQ and asynchronous updates reduce RAVT from 10.44--24.08 ms to 6.68--10.17 ms per image, comparable to standard SSL baselines (8.29--8.40 ms) even at 100k samples.
At \emph{inference} (test-time cost), retrieval is disabled and RAVT remains at 4.68 ms per image across all $N_u$, confirming \textbf{no extra inference-time overhead}.

% \paragraph{Training Overhead with Zero Inference Cost.}
% Table~\ref{tab:time_cost} summarizes the per-image runtime of RAVT under different unlabeled pool sizes.
% RAVT introduces an \emph{offline} one-time preprocessing cost to build the retrieval database, which remains within a tolerable range and is reusable across runs (41.71/52.14/81.07 ms for $N_u$=2k/4k/8k).
% During \emph{training}, the additional cost mainly comes from the Stage-I top-$k$ retrieval, yielding 10.44/12.36/15.75 ms per image as $N_u$ increases---still in the same order as standard SSL baselines (e.g., FixMatch-style methods at 8.13--8.40 ms) and notably cheaper than heavier pipelines such as MixMatch/ReMixMatch (12.99/24.71 ms).
% At \emph{inference} time, retrieval is not used; RAVT runs at 4.68 ms per image, essentially identical to the label-only model (4.64 ms), confirming \textbf{no extra inference-time overhead}.

\section{Conclusion and Limitations}
We present \textbf{RAVT}, a retrieval-augmented SSL pipeline that remains effective in challenging \emph{in-the-wild} distribution shifts. By grounding unlabeled utilization in neighborhood-level evidence, RAVT is \emph{complementary} to existing SSL methods and can be seamlessly combined with pseudo-labeling to further improve performance. Our current study focuses on image classification; extending RAVT to \emph{dense prediction} tasks (e.g., detection and segmentation) is a promising direction for future work.

% \newpage
% \section*{LLM Usage Statement}
% We used ChatGPT (OpenAI) to assist with English-language editing and improving the readability of the manuscript. All AI-assisted text was reviewed and revised by the authors, who take full responsibility for the content of the paper.

{
    \small
    \bibliographystyle{ieeenat_fullname}
    \bibliography{main}
}

\clearpage
\setcounter{page}{1}
\maketitlesupplementary

\section{Additional Experimental Results}
\label{app:additional_results}

We provide further evaluations to examine the robustness and generalizability of RAVT beyond the main benchmarks. Specifically, we investigate its performance under diverse cross-dataset distribution shifts, assess its robustness to different labeled-data selections across random seeds, and extend the evaluation to text classification.

\subsection{Cross-Dataset Generalization on Diverse Domains}
\label{app:diverse_domains}

% \begin{figure}[t]
% \vspace{-5mm}
% \centering
% \makebox[\linewidth][c]{%
%     \includegraphics[
%         width=0.8\linewidth,
%         trim=0bp 20bp 0bp 10bp,
%         clip
%     ]{images/diverse_datasets.pdf}%
% }
% \vspace{-6mm}
% \caption{
% \textbf{Evaluation on Diverse Datasets.}
% (a) Accuracy gains of RAVT over pseudo-labeling (PL) in Setting-III, with columns/rows denoting labeled/unlabeled datasets.
% (b) Accuracy (\%) of PL, RAVT, and RAVT+PL in Setting-IV with a mixed unlabeled pool from the other five datasets.
% }
% % \caption{
% % \textbf{Evaluation on Diverse Datasets.}
% % (a) Accuracy gains (percentage points) of RAVT over V-PET in Setting-III, where columns and rows denote labeled target and shifted unlabeled datasets, respectively.
% % (b) Accuracy (\%) of V-PET, RAVT, and RAVT+V-PET in Setting-IV, where the unlabeled pool mixes the remaining five datasets.
% % }
% \label{fig:diverse_datasets}
% \vspace{-8mm}
% \end{figure}

\begin{figure}[h]
    \vspace{0mm}
    \centering

    \includegraphics[
        width=\linewidth,
        trim=0bp 10bp 0bp 5bp,
        clip
    ]{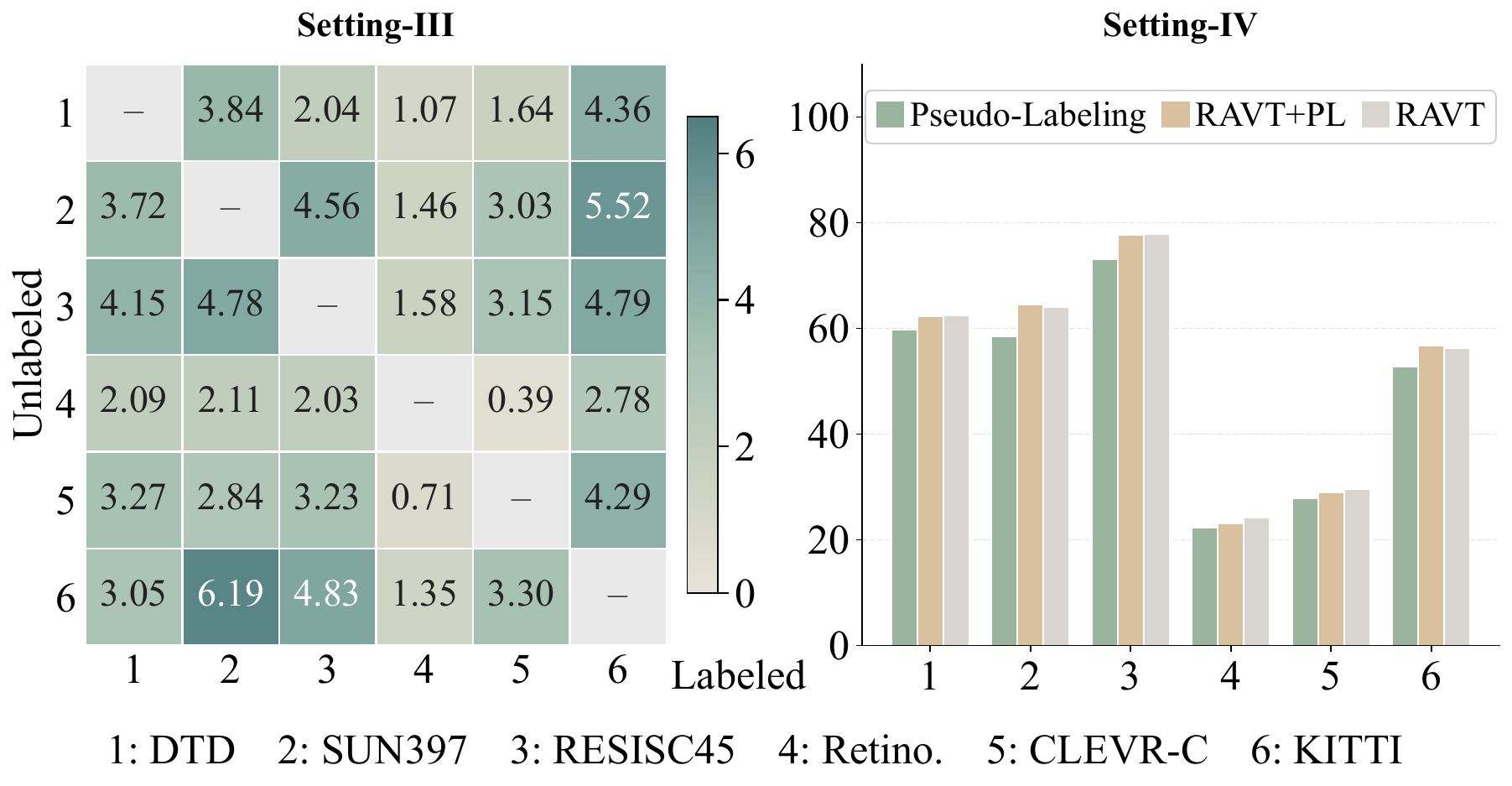}

    \vspace{-1mm}

    \caption{\textbf{Cross-dataset evaluation.}
Setting-III gains of RAVT over PL (left;
columns/rows denote labeled/unlabeled domains); Setting-IV results using the other five
datasets as the unlabeled pool (right).}

    \label{fig:diverse_datasets}
\vspace{-3mm}
\end{figure}

We further evaluate RAVT on six diverse datasets: DTD, SUN397, RESISC45, Retinopathy, CLEVR-C, and KITTI. In Setting-III, each dataset serves as the labeled target, while the other five datasets are individually used as unlabeled sources. In Setting-IV, the remaining five datasets are combined
into a heterogeneous unlabeled pool for each labeled target. As shown in Fig.~\ref{fig:diverse_datasets}, RAVT outperforms pseudo-labeling (PL) in most cross-dataset pairs under Setting-III and demonstrates consistent advantages across labeled targets under Setting-IV. These results further demonstrate the robustness of retrieval-backed neighborhood supervision under heterogeneous distribution shifts.

\subsection{Robustness Across Random Seeds}
\label{app:seed_robustness}

To evaluate the robustness of RAVT to labeled-data selection,
we conduct three independent runs under Setting-IV, using
different randomly sampled labeled subsets (4 shots per class)
for each seed.

\begin{table}[t]
\centering
\caption{\textbf{Robustness across random seeds under Setting-IV.}
Each seed uses a different randomly sampled labeled subset
(4 shots per class). Results are reported as classification
accuracy (\%) and mean $\pm$ standard deviation.}
\label{tab:seed_robustness}
\footnotesize
\renewcommand{\arraystretch}{1.1}
\setlength{\tabcolsep}{3pt}
\resizebox{\columnwidth}{!}{
\begin{tabular}{llcccc}
\toprule
\textbf{Dataset} & \textbf{Method}
& \textbf{Seed 1} & \textbf{Seed 2}
& \textbf{Seed 3} & \textbf{Mean $\pm$ Std} \\
\midrule
\multirow{2}{*}{CIFAR-10}
& FreeMatch & 80.15 & 73.42 & 77.83 & 77.13 $\pm$ 3.42 \\
& RAVT & \textbf{87.17} & \textbf{83.26} & \textbf{85.92}
& \textbf{85.45 $\pm$ 2.00} \\
\midrule
\multirow{2}{*}{CIFAR-100}
& SoftMatch & 53.78 & 46.91 & 51.43 & 50.71 $\pm$ 3.49 \\
& RAVT & \textbf{59.24} & \textbf{55.82} & \textbf{53.97}
& \textbf{56.34 $\pm$ 2.67} \\
\bottomrule
\end{tabular}
}
\end{table}

As shown in Table~\ref{tab:seed_robustness},
RAVT consistently outperforms the corresponding
pseudo-labeling baselines across all three seeds,
achieving average improvements of 8.32 and 5.64
percentage points on CIFAR-10 and CIFAR-100,
respectively. Moreover, RAVT exhibits lower standard
deviations, suggesting reduced sensitivity to
labeled-data selection under heterogeneous
unlabeled distributions.

\subsection{Generalization Beyond Vision: Results on AG News}
\label{app:ag_news}

To investigate whether retrieval-backed neighborhood supervision
generalizes beyond visual recognition, we further adapt RAVT
to text classification and evaluate it on AG News.
As shown in Table~\ref{tab:app_ag_news}, RAVT remains competitive
under near-i.i.d. conditions (Settings I and II) and achieves
substantial improvements over conventional pseudo-labeling
methods under distribution mismatch (Settings III and IV).
Moreover, integrating RAVT with existing SSL methods further
improves their performance, demonstrating the complementary
benefits of neighborhood-level evidence beyond the visual domain.

\begin{table}[h]
    \centering
    \caption{Results on \textbf{AG News} under four settings
    with increasing unlabeled-data distribution mismatch.
    RAVT achieves stronger robustness under Settings III
    and IV and complements conventional pseudo-labeling methods.}
    \label{tab:app_ag_news}
    \vspace{2mm}
    \footnotesize
    \resizebox{\columnwidth}{!}{%
    \begin{tabular}{l|c|c|c|c}
        \toprule
        \textbf{Method} & \textbf{Setting-I} & \textbf{Setting-II} &
        \textbf{Setting-III} & \textbf{Setting-IV} \\
        \midrule
        FixMatch           & 82.90 & 81.65 & 71.80 & 67.50 \\
        FlexMatch          & 84.51 & 83.82 & 74.35 & 69.85 \\
        SoftMatch          & 87.32 & 86.85 & 76.64 & 73.37 \\
        \midrule
        \textbf{RAVT}      & 85.48 & 85.70 & 82.46 & 81.32 \\
        RAVT + FixMatch    & 85.57 & 85.42 & 82.95 & 81.45 \\
        RAVT + FlexMatch   & 86.24 & 86.15 & 83.18 & 81.70 \\
        RAVT + SoftMatch   & \textbf{87.49} & \textbf{87.25} &
        \textbf{83.65} & \textbf{82.15} \\
        \bottomrule
    \end{tabular}%
    }
\end{table}

\section{Analysis of Potential Pretraining Leakage}
\label{app:leakage_analysis}
\begin{table*}[!t]
    \centering
    % \vspace{-15mm}
    \caption{Worst-case joint-leakage analysis under Settings III and IV.
    Each baseline entry reports
    \textbf{BLIP-2 zero-shot / BLIP-2 fine-tuned / original baseline
    pseudo-label} accuracy (\%). BLIP-2 is deliberately fine-tuned on the
    original unlabeled image--label pairs $(X_u,Y_u)$ before its predictions are
    used as pseudo-labels. Although this explicit exposure improves some
    baselines, their results remain substantially below \textbf{RAVT}, showing
    that potential pretraining leakage cannot account for the observed gains.}
    \label{tab:app_joint_leakage}
    \vspace{2mm}
    \resizebox{0.8\textwidth}{!}{%
        \begin{tabular}{l|c|c|c|c}
            \toprule
            \textbf{Method} & \textbf{CIFAR-10 (Setting-III)} &
            \textbf{CIFAR-10 (Setting-IV)} &
            \textbf{CIFAR-100 (Setting-III)} &
            \textbf{CIFAR-100 (Setting-IV)} \\
            \midrule
            Labeled Only & 75.78 & 75.78 & 49.90 & 49.90 \\
            FixMatch  & 71.93 / 79.12 / 75.29 & 63.29 / 63.38 / 63.65 &
                        46.91 / 52.46 / 51.75 & 45.64 / 47.88 / 53.25 \\
            FlexMatch & 68.74 / 75.48 / 69.56 & 63.82 / 66.14 / 65.72 &
                        45.27 / 49.83 / 47.28 & 44.89 / 45.92 / 50.70 \\
            FreeMatch & 73.11 / 80.05 / 74.02 & 72.84 / 78.41 / 77.33 &
                        41.83 / 46.55 / 45.64 & 43.71 / 51.23 / 50.66 \\
            SoftMatch & 69.56 / 78.31 / 70.90 & 71.97 / 72.18 / 73.49 &
                        43.58 / 50.12 / 46.91 & 47.67 / 49.34 / 54.29 \\
            \midrule
            \textbf{RAVT (Ours)} & \textbf{87.71} & \textbf{83.63} &
            \textbf{58.72} & \textbf{57.47} \\
            \bottomrule
        \end{tabular}%
    }
\end{table*}

\begin{table*}[!t]
    \centering
    % \vspace{-10mm}
    \caption{Comparison between CLIP and BLIP-2 under Settings III and IV.
    Each numerical entry reports \textbf{CLIP / BLIP-2} accuracy (\%). Although
    BLIP-2 is generally stronger, RAVT maintains a large advantage with either
    cross-modal model. The consistent improvements of RAVT-equipped variants
    over pure SSL baselines support the conclusion that the gains originate
    from retrieval-augmented neighborhood evidence rather than hidden
    pretraining leakage.}
    \label{tab:app_clip_replacement}
    \vspace{2mm}
    \resizebox{\textwidth}{!}{%
        \begin{tabular}{l|l|c|c|c|c}
            \toprule
            \textbf{Method} & \textbf{Backbone} &
            \textbf{CIFAR-10 (Setting-III)} &
            \textbf{CIFAR-10 (Setting-IV)} &
            \textbf{CIFAR-100 (Setting-III)} &
            \textbf{CIFAR-100 (Setting-IV)} \\
            \midrule
            FixMatch  & CLIP / BLIP-2 & 76.12 / 77.31 & 61.54 / 64.22 & 50.48 / 52.01 & 51.85 / 54.02 \\
            FlexMatch & CLIP / BLIP-2 & 70.25 / 71.42 & 63.41 / 65.98 & 47.33 / 48.82 & 48.26 / 50.73 \\
            FreeMatch & CLIP / BLIP-2 & 73.44 / 74.69 & 75.62 / 78.46 & 45.52 / 47.08 & 49.08 / 51.44 \\
            SoftMatch & CLIP / BLIP-2 & 70.18 / 71.41 & 70.93 / 73.85 & 45.61 / 47.03 & 52.24 / 54.87 \\
            \midrule
            \textbf{RAVT} & CLIP / BLIP-2 & 87.17 / 87.71 & 81.04 / 83.63 & 57.62 / 58.72 & 55.38 / 57.47 \\
            RAVT + FixMatch  & CLIP / BLIP-2 & 85.59 / 86.53 & 79.61 / 82.26 & 55.73 / 57.34 & 55.03 / 56.19 \\
            RAVT + FlexMatch & CLIP / BLIP-2 & 84.84 / 85.86 & 79.27 / 81.33 & 55.48 / 56.62 & 55.21 / 56.48 \\
            RAVT + FreeMatch & CLIP / BLIP-2 & 86.31 / 88.07 & 80.79 / 83.82 & 57.82 / 59.13 & 55.94 / 57.81 \\
            RAVT + SoftMatch & CLIP / BLIP-2 & \textbf{89.06 / 89.26} &
            \textbf{83.12 / 85.17} & \textbf{59.15 / 60.45} &
            \textbf{56.07 / 58.82} \\
            \bottomrule
        \end{tabular}%
        \vspace{-10mm}
    }
\end{table*}
Because RAVT uses a pretrained cross-modal model to derive implicit textual
semantics, we conduct two controlled experiments to examine whether its gains
can be attributed to hidden memorization or leakage from cross-modal
pretraining. First, we construct a deliberately unfavorable worst-case control
in which BLIP-2 is explicitly exposed to the original unlabeled image--label
pairs. Second, we replace BLIP-2 with CLIP and verify whether the advantage of
RAVT persists with a different pretrained cross-modal model.

\subsection{Worst-Case Joint Leakage of $(X_u,Y_u)$}
\label{app:joint_leakage}

Although there is no direct evidence that BLIP-2 or CLIP-style pretraining
memorizes the unlabeled image--label pairs used in our evaluation, we test a
strict worst-case scenario. Specifically, we fine-tune BLIP-2 on the original
unlabeled pairs $(X_u,Y_u)$, thereby forcing explicit exposure to the unlabeled
data space, and then use its predictions to replace the pseudo-labels of the
baseline SSL methods. Table~\ref{tab:app_joint_leakage} reports three values for
each baseline: performance using BLIP-2 zero-shot predictions, performance
using predictions from the explicitly fine-tuned BLIP-2, and performance using
the baseline's original pseudo-labels. Fine-tuning BLIP-2 improves several
baselines over raw zero-shot labeling, but all variants remain far below RAVT.
Thus, even explicit access to $(X_u,Y_u)$ cannot explain the performance margin
of the proposed method.

\subsection{Replacing BLIP-2 with CLIP}
\label{app:clip_replacement}

We further replace BLIP-2 with CLIP to determine whether the improvements are
specific to a particular cross-modal foundation model. As shown in
Table~\ref{tab:app_clip_replacement}, BLIP-2 generally provides stronger
features than CLIP, but the same overall conclusion holds for both backbones:
RAVT and all RAVT-equipped variants substantially outperform the corresponding
pure SSL baselines in the challenging mismatch settings. This result indicates
that the main gains arise from the retrieval-augmented neighborhood-evidence
mechanism rather than from hidden data leakage or a specific pretrained model.

\section{Additional Ablation Studies}
\label{app:additional_ablations}
\begin{table*}[!t]
    \centering
    % \vspace{-15mm}
    \caption{Effect of different auxiliary feature backbones in \textbf{RAVT}
    on CIFAR-10 and CIFAR-100 under four settings with increasing unlabeled-data
    mismatch difficulty. DINO-v3 supplies strong patch-level visual features
    and improves upon the ALBEF baseline. However, incorporating
    \textbf{BLIP-2} yields substantially larger gains, particularly in the
    challenging mismatch settings (Settings III and IV), demonstrating the
    importance of cross-modal semantic grounding rather than merely stronger
    local patch discrimination.}
    \label{tab:app_auxiliary_backbone}
    \vspace{2mm}
    \resizebox{\textwidth}{!}{%
        \begin{tabular}{l|l|c|c|c|c|c|c|c|c}
            \toprule
            \multirow{2}{*}{\textbf{Method}} &
            \multirow{2}{*}{\textbf{Backbone}} &
            \multicolumn{4}{c}{\textbf{CIFAR-10}} &
            \multicolumn{4}{c}{\textbf{CIFAR-100}} \\
            \cmidrule(lr){3-6} \cmidrule(lr){7-10}
            & & \textbf{Setting-I} & \textbf{Setting-II} &
            \textbf{Setting-III} & \textbf{Setting-IV} &
            \textbf{Setting-I} & \textbf{Setting-II} &
            \textbf{Setting-III} & \textbf{Setting-IV} \\
            \midrule
            \textbf{RAVT} & ALBEF           & 89.31 & 90.27 & 81.45 & 78.62 & 60.84 & 61.02 & 55.19 & 54.87 \\
            \textbf{RAVT} & ALBEF + DINO-v3 & 90.95 & 91.42 & 86.15 & 83.71 & 61.12 & 61.85 & 58.65 & 56.98 \\
            \textbf{RAVT} & ALBEF + BLIP-2  & \textbf{93.02} & \textbf{93.90} &
            \textbf{90.19} & \textbf{87.17} & \textbf{62.50} & \textbf{62.43} &
            \textbf{61.60} & \textbf{59.24} \\
            \bottomrule
        \end{tabular}%
    }
\end{table*}

\begin{table*}[!t]
    \centering
    % \vspace{-4mm}
    \caption{Effect of neighborhood size $K$ under the challenging mismatch
    settings. A small neighborhood provides insufficient consensus for
    suppressing severe OOD noise, whereas an overly large neighborhood may
    introduce semantically irrelevant samples and cause semantic drift. We use
    $K=26$ as the default because it provides the strongest overall trade-off
    across datasets and settings. Bold entries denote the best result in each
    column.}
    \label{tab:app_neighborhood_size}
    \vspace{2mm}
    \resizebox{\textwidth}{!}{%
    \begin{tabular}{l|c|c|c|c}
        \toprule
        \textbf{Neighborhood Size ($K$)} &
        \textbf{CIFAR-10 (Setting-III)} &
        \textbf{CIFAR-10 (Setting-IV)} &
        \textbf{CIFAR-100 (Setting-III)} &
        \textbf{CIFAR-100 (Setting-IV)} \\
        \midrule
        $K=8$  & 87.21 & 82.34 & 57.06 & 52.37 \\
        $K=16$ & 88.94 & 85.51 & 59.43 & 56.74 \\
        $K=22$ & 89.02 & 85.54 & 60.47 & 58.61 \\
        $K=24$ & \textbf{90.38} & 86.79 & 60.82 & 58.83 \\
        \textbf{$K=26$} & 90.19 & \textbf{87.17} & 61.60 & \textbf{59.24} \\
        $K=28$ & 89.62 & 87.03 & \textbf{61.94} & 59.08 \\
        $K=32$ & 88.71 & 86.82 & 60.77 & 58.69 \\
        $K=48$ & 85.93 & 84.41 & 58.61 & 56.51 \\
        \bottomrule
    \end{tabular}%
    \vspace{-15mm}
}
\end{table*}
This section provides additional ablations on the auxiliary feature backbone,
neighborhood size, global--local retrieval allocation, and PatchLex
hyperparameters. All default hyperparameters are selected using a
cross-validation strategy rather than by optimizing each individual test
setting.

\subsection{Effect of the Auxiliary Feature Backbone}
\label{app:auxiliary_backbone}

The global visual embedding $v_g(r)$ and the implicit textual semantics $t(r)$
are not both produced by BLIP-2. Specifically, $v_g(r)$ is extracted from the
visual backbone (ViT or ALBEF), whereas $t(r)$ is derived from the pretrained
cross-modal model BLIP-2. To separate the contribution of cross-modal semantic
grounding from that of stronger patch-level visual features, we replace BLIP-2
with DINO-v3 as a controlled visual-feature alternative. The comparison is
reported in Table~\ref{tab:app_auxiliary_backbone}.

The DINO-v3 control confirms that high-quality local visual representations do
improve robustness over the ALBEF-only baseline. Nevertheless, the full model
using BLIP-2 is consistently stronger, especially under severe mismatch. This
suggests that the improvement is driven primarily by cross-modal semantic
grounding, which helps isolate OOD noise, rather than by local patch-level
discriminative ranking alone.

\subsection{Effect of Neighborhood Size}
\label{app:neighborhood_size}

We select the neighborhood size $K$ through cross-validation and report its
sensitivity under the challenging mismatch settings in
Table~\ref{tab:app_neighborhood_size}.

A small $K$ lacks sufficient neighborhood consensus to suppress severe OOD
noise, while a large $K$ increases the probability of retrieving irrelevant
samples and therefore causes semantic drift. Although $K=24$ and $K=28$ attain
isolated per-column maxima, $K=26$ achieves the highest average accuracy across
the four evaluated cases and is consequently adopted as the cross-validated
default.

\subsection{Global--Local Retrieval Allocation}
\label{app:retrieval_allocation}

Table~\ref{tab:app_retrieval_allocation} studies different allocations between
the global retrieval branch and the PatchLex retrieval branch.

\begin{table}[h]
    \centering
    \caption{Effect of different allocations between global retrieval and
    PatchLex retrieval under Setting-IV. Neither branch alone is optimal:
    global retrieval provides coarse semantic recall, whereas PatchLex provides
    fine-grained local discrimination. A balanced allocation yields the best
    performance.}
    \label{tab:app_retrieval_allocation}
    \vspace{2mm}

    \scriptsize
    \begin{tabular}{c|c|c|c}
        \toprule
        \textbf{Global} & \textbf{PatchLex} &
        \textbf{CIFAR-10 (Setting-IV)} &
        \textbf{CIFAR-100 (Setting-IV)} \\
        \midrule
        26 & 0  & 84.12 & 55.34 \\
        20 & 6  & 85.45 & 56.81 \\
        13 & 13 & \textbf{87.17} & \textbf{59.24} \\
        6  & 20 & 86.63 & 58.45 \\
        0  & 26 & 85.91 & 57.62 \\
        \bottomrule
    \end{tabular}
\end{table}

Global retrieval captures macro-level semantic context but is less robust to
extreme corruptions when used alone. In contrast, PatchLex recovers robust,
fine-grained local concepts, but lacks the broader semantic coverage provided
by the global branch. The balanced $13{:}13$ allocation therefore combines the
complementary strengths of both branches and performs best on both datasets.

\subsection{Sensitivity to the PatchLex Parameter}
\label{app:patchlex_hyperparameter}
\begin{table}[h]
    \centering
    \caption{Sensitivity analysis of the BM25-style PatchLex parameter
    $k_{\mathrm{lex}}$ on CIFAR-100 under \textbf{Setting-IV}. We adopt the
    classical default $k_{\mathrm{lex}}=1.5$. Performance remains stable over
    a broad parameter range, indicating that PatchLex is not overly sensitive
    to this parameter.}
    \label{tab:app_patchlex_hyperparameter}
    \vspace{2mm}
    \scriptsize
    \begin{tabular}{lccccc}
        \toprule
        $k_{\mathrm{lex}}$ & 0.5 & 1.2 & \textbf{1.5} & 2.0 & 3.0 \\
        \midrule
        CIFAR-100 Setting-IV
        & 58.97 & 59.21 & \textbf{59.24} & 59.18 & 58.85 \\
        \bottomrule
    \end{tabular}
\end{table}
Table~\ref{tab:app_patchlex_hyperparameter} reports the sensitivity of
PatchLex to the BM25-style parameter $k_{\mathrm{lex}}$. We use the classical
default $k_{\mathrm{lex}}=1.5$, selected through cross-validation.

The results vary only slightly around the selected default, showing that
PatchLex remains stable across a broad range of $k_{\mathrm{lex}}$ values and
that its performance does not depend on narrowly tuned parameter choices.

% \section{Rationale}
% \label{sec:rationale}
% % 
% Having the supplementary compiled together with the main paper means that:
% % 
% \begin{itemize}
% \item The supplementary can back-reference sections of the main paper, for example, we can refer to \cref{sec:intro};
% \item The main paper can forward reference sub-sections within the supplementary explicitly (e.g. referring to a particular experiment); 
% \item When submitted to arXiv, the supplementary will already included at the end of the paper.
% \end{itemize}
% % 
% To split the supplementary pages from the main paper, you can use \href{https://support.apple.com/en-ca/guide/preview/prvw11793/mac#:~:text=Delete%20a%20page%20from%20a,or%20choose%20Edit%20%3E%20Delete).}{Preview (on macOS)}, \href{https://www.adobe.com/acrobat/how-to/delete-pages-from-pdf.html#:~:text=Choose%20%E2%80%9CTools%E2%80%9D%20%3E%20%E2%80%9COrganize,or%20pages%20from%20the%20file.}{Adobe Acrobat} (on all OSs), as well as \href{https://superuser.com/questions/517986/is-it-possible-to-delete-some-pages-of-a-pdf-document}{command line tools}.

\end{document}